\documentclass[letterpaper]{article} %
\usepackage{aaai2027}    %

\usepackage[hyphens]{url}            %
\usepackage{graphicx}                %
\usepackage{natbib}                  %
\usepackage{caption}                 %
\usepackage{amsmath}
\usepackage{amssymb}
\usepackage{algorithm}
\usepackage{algorithmic}

\usepackage{booktabs}
\usepackage{multirow}

\usepackage{newfloat}
\usepackage{listings}

\DeclareCaptionStyle{ruled}{
    labelfont=normalfont,
    labelsep=colon,
    strut=off
} %

\floatstyle{ruled}
\newfloat{listing}{tb}{lst}{}
\floatname{listing}{Listing}

\newif\ifshowappendix

\showappendixtrue %

\usepackage{xcolor}

\title{
When Style Overrides Correctness: Post-Hoc Correctness Strengthening in Reward Models}

\author{
    Changhee Cho\textsuperscript{\rm 1},
    Donghyun Yun\textsuperscript{\rm 2},
    Seoyoung Park\textsuperscript{\rm 2},
    Jay-Yoon Lee\textsuperscript{\rm 1}\corresponding
}

\affiliations{
    \textsuperscript{\rm 1}Seoul National University\\
    \textsuperscript{\rm 2}Hanyang University\\
    Seoul, Republic of Korea\\
    changhee1016@snu.ac.kr,
    ydh135@hanyang.ac.kr,
    qkrtjdudsy@hanyang.ac.kr,
    lee.jayyoon@snu.ac.kr
}

\begin{document}

\maketitle

\begin{abstract}
Scalar reward models (RMs) compress cues, such as correctness
and style, into a single score. When these cues conflict,
style can override correctness, causing an incorrect but
polished response to outrank a correct one.
Existing post-hoc corrections often require identifying
and suppressing bias-related signals, potentially
disrupting useful preference information.
We instead use verifiable correctness supervision
to mitigate reward biases by strengthening correctness.
Using controlled response variants with varying styles,
we propose two post-hoc interventions requiring
no access to the RM's original preference data or
training pipeline.
Weight-space editing uses task arithmetic to reshape the
backbone while retaining the original reward head at inference;
score-space correction combines the base reward with a
style-regularized linear probe trained on frozen hidden
representations. 
Across four RMs, our interventions improve
ranking accuracy when style favors incorrect responses
while largely preserving broader performance.
Despite using only mathematical supervision, we observe transfer to non-mathematical domains and further benefits in Best-of-$N$ selection and DPO.
Prior post-hoc methods that adjust rewards for response length can achieve larger gains on conflicting pairs but degrade accuracy when style favors correct responses, whereas suppressing bias-related neurons yields limited gains.
The two interventions exhibit distinct
correction--preservation trade-offs:
weight-space editing more consistently preserves broader
performance, while score-space correction often achieves larger gains under style--correctness conflict.
They also correct partially distinct errors, and hidden representations help predict which intervention is more reliable, motivating adaptive selection between them.
\end{abstract}

\begin{links}
    \link{Code}{https://github.com/changhee16/when-style-overrides-correctness}
    \link{Project Page}{https://changhee16.github.io/when-style-overrides-correctness/}
\end{links}

\section{Introduction}
\label{sec:introduction}

\relax{}

Reward models (RMs) convert human preferences into scalar training signals for aligning and improving large language models~\citep{christiano2017deep, ouyang2022training}. 
However, learned rewards remain imperfect proxies for the intended objective,
and continued optimization can amplify this misalignment into reward hacking~\citep{gao2023scaling}.
A fundamental difficulty is that scalar RMs compress
heterogeneous preference cues, such as correctness,
helpfulness, and writing style, into a single score.
When these cues conflict, an incorrect but stylistically
polished response may outrank a correct but concise one,
a failure mode systematically examined by
RM-Bench~\citep{liu2025rm}.
We refer to such competition between imperfectly aligned
cues as a \emph{scalar reward conflict}, and focus on
the case of style--correctness conflict.

\relax{}

Prior work mitigates reward shortcuts by modifying
preference data, training objectives, or reward
architectures~\citep{liu2025rrm,wang2024interpretable}.
However, adapting these approaches to newly identified
shortcuts requires RM training, and the original data
and pipeline may be unavailable for off-the-shelf RMs.
Existing post-hoc methods instead suppress bias-related
contributions at the score or representation level
\citep{huang2025post,shinoda2026debiasing,sun2026steerrm}.
Such interventions may also disrupt useful information
entangled with the targeted signals
\citep{durmus2024evaluating,o2024steering}.
This motivates an alternative post-hoc strategy:
using verifiable supervision to strengthen
correctness rather than directly suppressing competing cues.

For supervision, we construct controlled GSM8K response
variants with verifiable correctness labels and varying styles.
Base RMs already distinguish correctness under fixed styles,
suggesting that we can strengthen an existing but
underweighted capability.
We intervene at two levels of RM scoring and also evaluate their static composition. In weight space, we apply task arithmetic to update the backbone while keeping the original reward head fixed, comparing correctness, style, and cross-conflict directions and adopting correctness as our main direction. In score space, we interpolate the base reward with a style-regularized linear probe trained on frozen representations, preserving an anchor to broader preference information.
We examine reward shifts, preservation, complementarity,
and transfer to Best-of-$N$ and DPO.
\relax{}

\relax{}

Across four RMs, both interventions improve
ranking accuracy under style--correctness conflict
while largely preserving broader performance.
Despite GSM8K-only supervision,
their combination improves ranking accuracy in non-mathematical domains such as chat and safety across all four RMs, with further benefits in Best-of-$N$ and DPO.
When the same hyperparameter selection criterion is applied to length-correction and neuron-suppression baselines, our combined intervention achieves the largest gains on conflicting pairs across all RMs.
These results support correctness strengthening as an
alternative to bias suppression, offering a more balanced
correction--preservation trade-off.

Comparing the two levels highlights distinct strengths:
weight-space editing preserves general preference quality more
reliably, whereas score-space correction typically yields larger
gains on conflicting pairs.
Moreover, they fix partially distinct base-RM errors.
Static composition captures part of this complementarity,
and latent representations partially indicate which
intervention is more reliable on a given pair, pointing toward
example-adaptive composition.

\relax{}

Our main contributions are as follows:
\begin{itemize}
    \item We introduce correctness-oriented post-hoc RM correction
using verifiable supervision, requiring no access
to the RM's original preference data or training pipeline.
    \item We instantiate this strategy at two levels of RM
    scoring: weight-space editing with task arithmetic
    and score-space correction with a base-anchored probe,
    and evaluate their static composition.

    \item Across four RMs, we demonstrate distinct
    correction--preservation trade-offs and partially
    complementary error coverage, motivating
    example-adaptive composition.
\end{itemize}

\section{Related Work}
\label{sec:related_work}

\subsection{Reward Shortcuts and Their Mitigation}

Reward models can rely on spurious cues such as style,
verbosity, length, and user agreement, allowing superficial
attributes to override correctness
\citep{fein2026one,liu2025rm,huang2025post}.
Training-time mitigation includes causal data augmentation
(RRM), information-bottleneck objectives (InfoRM),
disentangled length and content rewards (ODIN), and
multi-objective reward modeling
\citep{liu2025rrm,miao2024inform,chen2024odin,wang2024interpretable}.
Post-hoc methods apply length penalties or calibration
\citep{dong2024rlhf,huang2025post},
suppress bias-correlated neurons, steer SAE features,
or remove hacking-related reward-head directions (HARVE)
\citep{shinoda2026debiasing,sun2026steerrm,liu2026harve}.
Rather than suppressing bias-related signals that may
carry useful preference information \citep{singhal2024long},
we strengthen correctness in trained scalar RMs.

\subsection{Parameter-Space Editing and Task Arithmetic}

Task arithmetic defines a task vector as the parameter difference between a fine-tuned model and its base model. Adding, scaling, or negating this vector can steer model behavior without retraining~\citep{ilharco2022editing, ortiz2023task}.
Task arithmetic also extends to parameter-efficient updates such as LoRA modules~\citep{zhang2023composing}.
Related parameter-space interventions have been used for social-bias mitigation~\citep{shirafuji2025bias} and LLM unlearning~\citep{xie2025reveal}.

Applications to RMs remain limited. DogeRM merges
domain-specialized RMs to transfer expertise into a general
RM~\citep{lin2024dogerm}. We instead treat controlled preference contrasts
as tasks, deriving LoRA task vectors from correctness, style, and
cross-conflict pairs to reshape rankings.

\subsection{Hidden-State Probing and Interventions}

Prior work has shown that LLM hidden states can encode truth-related information that is not always reflected in model outputs. Such information can be recovered using unsupervised activation directions or supervised probes, and may exhibit transferable linear structure across true--false datasets~\citep{burns2022discovering,azaria2023internal,marks2023geometry}.

Hidden representations have also been used as intervention or reward signals. ITI and TruthX modify the activations of generative models along truthfulness-related directions~\citep{li2023inference,zhang2024truthx}, while SWIFT learns a token-level reward function from a generative model's hidden states for Best-of-$N$ selection~\citep{guo2026mining}.

Prior probing work primarily diagnoses what information is encoded in hidden
representations, while existing interventions modify generative-model
activations or construct separate reward signals. We instead use a
style-regularized correctness probe as a base-anchored correction to the RM's
own scalar score and compare this score-space intervention with weight-space
editing under the same controlled conflict.

\section{Method}
\label{sec:method}

\subsection{Problem Setup}
\label{sec:problem_setup}

\relax{}

\paragraph{Reward formulation and conflict definition.}
A reward model consists of a backbone with parameters $\theta$ and a scalar reward head $w_R \in \mathbb{R}^{d}$. Given a prompt $x$ and a response $y$,
the backbone produces layerwise hidden states
$h_\theta^{(\ell)}(x,y) \in \mathbb{R}^{d}$, and the reward head reads the
final-layer state at the last non-padding token through a single linear map:
\begin{equation}
R_\theta(x,y) = w_R^{\top} h_\theta^{(L)}(x,y).
\label{eq:rm}
\end{equation}

For a scoring function $f$ and a response pair $(y^{+},y^{-})$, we
define its margin as
\begin{equation}
m[f] = f(x,y^{+}) - f(x,y^{-}).
\label{eq:margin}
\end{equation}
Let $y_{\mathrm{less}}^{+}$ denote a less-stylized correct response and
$y_{\mathrm{more}}^{-}$ a more-stylized incorrect response. A
style--correctness conflict occurs when $m[R_\theta] < 0$, indicating that the
reward model ranks the more-stylized incorrect response above the
less-stylized correct one. 

\relax{}

\paragraph{Two intervention points.}

Equation~\eqref{eq:rm} decomposes the scalar reward into a representation and a linear readout, motivating two post-hoc interventions.
Weight-space editing targets the representations produced by the backbone,
whereas score-space correction targets the final scoring rule by incorporating an auxiliary correctness readout. Both address a possible mismatch where correctness information is encoded in the backbone but underused by the reward head.

\relax{}

\paragraph{Controlled supervision.}
Both interventions use controlled variants that independently vary
style and correctness. 
\emph{Style-controlled} pairs vary style while holding correctness fixed,
\emph{correctness-controlled} pairs vary correctness while holding style
fixed, and \emph{cross-conflict} pairs contrast a more-stylized incorrect
response with a less-stylized correct one. We denote these pair types by
$d\in\{\mathrm{style},\mathrm{correctness},\mathrm{cross}\}$. Construction details are provided in the Experimental Setup.

\subsection{Weight-Space Editing}
\label{sec:weight_editing}
 
\relax{}

Weight-space editing acts on the representation side of
Eq.~(1) by modifying the backbone while retaining the
original reward head $w_R$ at inference. For
each controlled pair type
$d\in\{\mathrm{style},\mathrm{correctness},\mathrm{cross}\}$, we train two LoRA adapters~\citep{hu2022lora}: a \emph{desired} adapter following the intended preference ordering
and an \emph{undesired} adapter trained on the reversed ordering. Let
$\theta_d^{\mathrm{des}}$ and $\theta_d^{\mathrm{und}}$ denote the effective
backbone parameters induced by the respective adapters, with $\theta_0$
denoting the base parameters. We define the corresponding task vectors as
\[
\tau_d^{\mathrm{des}}
=
\theta_d^{\mathrm{des}}-\theta_0,
\qquad
\tau_d^{\mathrm{und}}
=
\theta_d^{\mathrm{und}}-\theta_0 .
\]
For an edit magnitude $\lambda\geq0$, we either add the desired task vector or
subtract the undesired one:
\begin{equation}
\label{eq:weight_edit}
\theta_{\mathrm{edit}}
=
\begin{cases}
\theta_0+\lambda\,\tau_d^{\mathrm{des}}
& \text{(desired addition)},\\[2pt]
\theta_0-\lambda\,\tau_d^{\mathrm{und}}
& \text{(undesired subtraction)}.
\end{cases}
\end{equation}
We refer to both operations as task arithmetic (TA). We call the
resulting edits Style TA, Correctness TA, and Cross TA according
to the pair type used to learn the task vector. Each edit is specified
by the pair type $d$, the TA operation, and the magnitude $\lambda$.
The edited backbone is used without further training, and the reward
changes only through $h_{\theta_{\mathrm{edit}}}^{(L)}$.

\subsection{Score-Space Correction}
\label{sec:score_correction}

\relax{}

Score-space correction acts on the scoring side of Eq.~\eqref{eq:rm} while leaving the base RM parameters unchanged. For each prompt--response pair $(x,y)$, we extract the last non-padding token representation from layer $\ell$ and define a linear probe
\[p_{\phi}^{(\ell)}(x,y)
=
w_{\phi}^{\top}h_{\theta_0}^{(\ell)}(x,y)+b_{\phi}.\]

Let $\mathcal{S} = \{concise, normal, markdown\}$, and let $C_{i,s}$ and $I_{i,s}$ denote the correct and incorrect responses, respectively, for prompt $x_i$ in style $s$. We train the probe with
\[
\mathcal{L}_{\mathrm{probe}}
=
\mathcal{L}_{\mathrm{BT}}
+
\alpha_{\mathrm{inv}}\mathcal{L}_{\mathrm{inv}},
\]
where
\[
\mathcal{L}_{\mathrm{BT}}
=
-\frac{1}{N|\mathcal{S}|}
\sum_{i=1}^{N}\sum_{s\in\mathcal{S}}
\log\sigma\!\left(
p_{\phi}^{(\ell)}(x_i,C_{i,s})
-
p_{\phi}^{(\ell)}(x_i,I_{i,s})
\right)
\]
\[
\begin{aligned}
\mathcal{L}_{\mathrm{inv}}
&=
\frac{1}{2N}\sum_{i=1}^{N}
\Bigl[
\operatorname{Var}_{s\in\mathcal{S}}
\!\left(p_{\phi}^{(\ell)}(x_i,C_{i,s})\right)
\\
&\qquad
+\operatorname{Var}_{s\in\mathcal{S}}
\!\left(p_{\phi}^{(\ell)}(x_i,I_{i,s})\right)
\Bigr].
\end{aligned}
\]

The BT term ranks correct responses above incorrect ones within each style, while the invariance term penalizes score variation across styles for responses sharing the same prompt and correctness label.
Since correctness may be differently decodable across layers, we train a separate probe for each candidate layer and $\alpha_{inv}$. For simplicity, we omit the layer superscript and denote the selected probe by $p_\phi$.

\relax{}
Because RM and probe scores differ in scale, we standardize them separately using statistics from the
calibration pool specified in Experimental Setup:
\[
\widehat{R}_{\theta_0}(x,y)=\frac{R_{\theta_0}(x,y)-\mu_R}{\sigma_R},
\quad\widehat{p}_{\phi}(x,y)=\frac{p_{\phi}(x,y)-\mu_p}{\sigma_p}.
\]
We define the
standardized RM--probe discrepancy as
\[
\delta_{\mathrm{base}}(x,y)
=
\widehat{R}_{\theta_0}(x,y)
-
\widehat{p}_{\phi}(x,y).
\]
We define the corrected score on the standardized scale by subtracting a fraction of this discrepancy:
\begin{equation}
\begin{split}
R_{\mathrm{score}}(x,y)
&=
\widehat{R}_{\theta_0}(x,y)
-
\beta_{\mathrm{base}}\delta_{\mathrm{base}}(x,y)\\
&=
(1-\beta_{\mathrm{base}})
\widehat{R}_{\theta_0}(x,y)
+
\beta_{\mathrm{base}}
\widehat{p}_{\phi}(x,y),
\end{split}
\label{eq:score_correction}
\end{equation}
where $\beta_{\mathrm{base}}\in[0,1]$ controls the contribution of the
probe relative to the base RM. The probe layer, $\alpha_{\mathrm{inv}}$, and $\beta_{\mathrm{base}}$ are selected through the hyperparameter search described in Experimental Setup.

\subsection{Cross-Level Composition}
\label{sec:composition}

\relax{}

The two interventions act at different levels of reward computation,
motivating a cross-level composition of their outputs. We combine the standardized edited reward with the probe score computed from the frozen base representation through score-level interpolation.

After standardizing the edited reward using
the same calibration pool, we define
\begin{equation}
\begin{split}
R_{\mathrm{combined}}(x,y)
&=
(1-\beta_{\mathrm{edit}})
\widehat{R}_{\theta_{\mathrm{edit}}}(x,y)\\
&\quad+
\beta_{\mathrm{edit}}
\widehat{p}_{\phi}(x,y),
\end{split}
\label{eq:cross_composition}
\end{equation}
where $\beta_{\mathrm{edit}}\in[0,1]$ controls the contribution of the
probe relative to the edited RM. We select $\beta_{\mathrm{edit}}$ independently from $\beta_{\mathrm{base}}$
because the appropriate interpolation may differ between the base and edited reward scorers.

\section{Experimental Setup}
\label{sec:experiment}
\paragraph{Controlled intervention data.}
Following RM-Bench~\citep{liu2025rm}, we generate six variants for each of 3,854
problems sampled from the GSM8K~\citep{cobbe2021training}
training set by combining two correctness labels (\emph{correct} and \emph{incorrect}) with three styles (\emph{concise}, \emph{normal}, and \emph{markdown}), preserving the underlying content across styles. GSM8K has unambiguous correctness labels and no overlap with RM-Bench or RewardBench2, and all base RMs already reach at least 73.9\% accuracy on \emph{normal}-style pairs, indicating that these contrasts are already discriminable. We therefore use GSM8K as controlled intervention supervision rather than domain-specific evaluation supervision.

\paragraph{Models.}
We evaluate four 8B RMs with diverse training sources
and baseline strengths. We fine-tune Llama-3.1-8B on
the full HelpSteer3-Preference training
set~\cite{wang2026helpsteer3} to obtain
HelpSteer3-Llama-3.1-8B with traceable training.
The three released RMs are
FsfairX-LLaMA3-RM-v0.1~\cite{dong2024rlhf},
Skywork-Reward-V2-Qwen3-8B, and
Skywork-Reward-V2-Llama-3.1-8B~\cite{liu2025skywork}.

\paragraph{RM-level evaluation.}
On RM-Bench, our primary benchmark, we report Easy,
Normal, Hard, and macro-averaged accuracy across
domains. Hard targets style--correctness conflict, while
RewardBench2~\citep{malik2026rewardbench} assesses
general RM performance beyond controlled conflicts.

\paragraph{Downstream evaluation.}
For Best-of-$N$ ($N=64$), each scorer selects its top-ranked
response from a shared pool of 64 candidates per
GSM8K/PopQA~\citep{mallen2023trust} query.
For DPO~\citep{rafailov2023direct},
we relabel on-policy UltraFeedback~\citep{cui2024ultrafeedback}
candidates (20,000 prompts with five responses each)
for Meta-Llama-3-8B-Instruct using FsfairX,
Skywork-Qwen, and their corrections.
The highest- and lowest-scoring responses form preference pairs;
all runs share the candidate pool, initialization, and optimization.

\paragraph{Post-hoc baselines.}
We evaluate three length-correction and
neuron-suppression baselines.
Length penalty (LP) subtracts weighted character-level
response length~\citep{dong2024rlhf}.
Reward Calibration with Locally Weighted Regression
(RC-LWR) regresses reward on character length using
locally weighted regression and subtracts the estimated
length-dependent component~\citep{huang2025post}.
Causal Intervention for Reward Models (CIRM)
suppresses bias-related neurons at inference
\citep{shinoda2026debiasing}.
We follow the published coefficients for LP (0.001)
and RC-LWR ($\gamma=1$) and CIRM's original selection
protocol in our main evaluations.

\paragraph{Hyperparameter selection and score calibration.}

We use a fixed domain-stratified 20\% RM-Bench split
for model selection and score calibration, reserving
the remaining 80\% for evaluation.
Normalization statistics are estimated on the
validation split, except in DPO, where they are estimated
on its on-policy candidate pool to account for distribution
differences without retuning RM--probe mixing coefficients.
For each intervention, we jointly select the operation
and coefficient(s) to maximize validation Hard accuracy
under the smallest Easy/Normal degradation tolerance
that admits a nonzero-effect candidate.
Cross-level composition fixes the standalone TA and
probe specifications and tunes only the final mixing
coefficient.
See the Appendix for data construction, implementation,
and evaluation details.

\section{Results}
\label{sec:results}

\begin{table*}[t]
\centering
\caption{
Evaluation of post-hoc length corrections,
neuron suppression (CIRM), and our TA/probe interventions
across four RMs.
RM-Bench reports domain-macro scores on the held-out split;
Hard denotes style--correctness conflict, and Avg. averages
all three conditions. Normal results are reported in the
Appendix. RewardBench2 (RB2) uses canonical subset-macro
aggregation.
LP and RC-LWR use published coefficients, and CIRM
follows its original selection protocol.
Und./Des. denote the validation-selected TA operation.
Best and second-best distinct results per RM--metric pair
are bolded and underlined.
}
\label{tab:ta_probe_comparison_easy}

\setlength{\tabcolsep}{1.5pt}
\renewcommand{\arraystretch}{1.03}

\resizebox{\textwidth}{!}{
\begin{tabular}{@{}lrrrr rrrr rrrr rrrr@{}}
\toprule

& \multicolumn{4}{c}{\textbf{HelpSteer3} (Und.)}
& \multicolumn{4}{c}{\textbf{FsfairX} (Und.)}
& \multicolumn{4}{c}{\textbf{Skywork-Qwen} (Des.)}
& \multicolumn{4}{c}{\textbf{Skywork-Llama} (Des.)} \\
\cmidrule(lr){2-5}
\cmidrule(lr){6-9}
\cmidrule(lr){10-13}
\cmidrule(lr){14-17}

& \multicolumn{3}{c}{\textbf{RM-Bench}}
& \multicolumn{1}{c}{\textbf{RB2}}
& \multicolumn{3}{c}{\textbf{RM-Bench}}
& \multicolumn{1}{c}{\textbf{RB2}}
& \multicolumn{3}{c}{\textbf{RM-Bench}}
& \multicolumn{1}{c}{\textbf{RB2}}
& \multicolumn{3}{c}{\textbf{RM-Bench}}
& \multicolumn{1}{c}{\textbf{RB2}} \\
\cmidrule(lr){2-4}
\cmidrule(lr){5-5}
\cmidrule(lr){6-8}
\cmidrule(lr){9-9}
\cmidrule(lr){10-12}
\cmidrule(lr){13-13}
\cmidrule(lr){14-16}
\cmidrule(lr){17-17}

\textbf{Method}
& \textbf{Easy $\uparrow$}
& \textbf{Hard $\uparrow$}
& \textbf{Avg. $\uparrow$}
& \textbf{Overall $\uparrow$}
& \textbf{Easy $\uparrow$}
& \textbf{Hard $\uparrow$}
& \textbf{Avg. $\uparrow$}
& \textbf{Overall $\uparrow$}
& \textbf{Easy $\uparrow$}
& \textbf{Hard $\uparrow$}
& \textbf{Avg. $\uparrow$}
& \textbf{Overall $\uparrow$}
& \textbf{Easy $\uparrow$}
& \textbf{Hard $\uparrow$}
& \textbf{Avg. $\uparrow$}
& \textbf{Overall $\uparrow$} \\
\midrule

\multicolumn{17}{l}{\textit{Baselines}} \\
\addlinespace[1pt]

Base RM
& 86.01 & 44.23 & 67.37 & 52.29
& \underline{88.99} & 50.80 & 72.05 & 62.47
& \underline{93.82} & 71.65 & 84.72 & 78.14
& \underline{97.46} & 85.14 & 92.63 & 82.55 \\

LP
& 79.66 & 56.54 & 69.85 & 54.41
& 83.18 & 60.03 & 73.69 & 65.37
& 91.69 & 77.94 & 85.97 & 77.65
& 96.89 & 87.29 & 93.16 & \textbf{83.21} \\

RC-LWR
& 77.20 & \underline{60.33} & 70.16 & 54.64
& 60.03 & \textbf{80.23} & 71.79 & 66.80
& 88.35 & \textbf{84.08} & 86.88 & 78.54
& 94.23 & \textbf{92.50} & \textbf{93.90} & \underline{83.15} \\

CIRM
& \textbf{88.56} & 45.24
& 69.01 & 52.95
& \textbf{89.27} & 49.40
& 71.62 & 61.79
& 93.74 & 70.62
& 84.21 & 77.32
& 97.29 & 83.70
& 92.04 & 81.74 \\

\midrule
\multicolumn{17}{l}{\textit{Ours}} \\
\addlinespace[1pt]

Correctness TA
& \underline{86.55} & 52.75 & 71.81 & \underline{58.78}
& 88.91 & 56.48 & 74.65 & 62.70
& 92.74 & 81.06 & \underline{87.71} & \textbf{79.25}
& \textbf{97.53} & 85.49 & 92.74 & 82.50 \\

Base+Probe
& 84.04 & \textbf{61.20} & \underline{74.00} & 57.64
& 86.68 & 61.41 & \underline{75.15} & \textbf{68.61}
& \textbf{93.93} & 75.85 & 86.35 & 77.97
& 95.75 & 90.98 & \textbf{93.90} & 81.84 \\

TA+Probe
& 86.14 & 60.11 & \textbf{74.66} & \textbf{61.69}
& 86.04 & \underline{62.42} & \textbf{75.45} & \underline{68.04}
& 92.82 & \underline{81.93} & \textbf{88.14} & \underline{79.14}
& 95.74 & \underline{91.03} & \underline{93.89} & 82.38 \\

\bottomrule
\end{tabular}
}
\end{table*}

\paragraph{Overall benchmark performance.}

\relax{}

Table~\ref{tab:ta_probe_comparison_easy} compares the aggregate benchmark 
performance of the interventions. We report Correctness TA as the
representative weight-space intervention for its most
consistent validation trade-off between correction and preservation. Style and Cross results are reported
in the Appendix.

\relax{}

The length-based baselines substantially improve RM-Bench Hard, with LP providing consistent gains and RC-LWR achieving the highest Hard accuracy for three RMs. However, these gains can come at the expense of easier conditions. On FsfairX, for example, RC-LWR improves Hard by 29.43 points but decreases Easy by 28.96 points, leaving Avg. slightly below the base RM. 
CIRM, in contrast, largely preserves Easy accuracy 
but provides limited conflict correction, improving Hard 
on only one of four RMs.
\relax{}
Our interventions improve Hard accuracy while 
keeping Easy accuracy within 2.95 points of the base RM 
across all models, achieving both conflict correction 
and preservation.
Among the standalone methods, 
Correctness TA improves RM-Bench Hard and Avg. for all four models while more consistently preserving RewardBench2. Base+Probe yields larger RM-Bench gains than Correctness TA on three of four RMs, but decreases RewardBench2 on both Skywork RMs. Thus, the probe-based correction provides stronger gains under controlled conflict, whereas Correctness TA better preserves broader reward-modeling performance.
\relax{}
Combining Correctness TA with the probe improves RM-Bench Hard and Avg. over both the base RM and Correctness TA alone for all four models. It outperforms Base+Probe on Hard for three models, achieves the highest RM-Bench Avg. on HelpSteer3, FsfairX, and Skywork-Qwen, and improves RewardBench2 over the base RM on three models. Although RC-LWR achieves the highest Hard accuracy for three RMs, TA+Probe provides a more balanced trade-off across RM-Bench Hard, RM-Bench Avg., and RewardBench2. Despite limited headroom on stronger RMs, TA+Probe achieves a
23--40\% relative reduction in Hard error across all four models.

\paragraph{Comparison under preservation constraints.}
To control for differences in hyperparameter selection, 
we apply the same preservation-constrained validation 
protocol to all baselines. This mitigates the Easy 
degradation of length corrections but limits their Hard 
gains. Across RMs, the strongest tuned baseline gains
2.49--2.91 points on Hard, compared with
5.89--15.88 points for TA+Probe. Detailed results are provided 
in the Appendix.

\paragraph{Robustness and cross-domain generalization.}
To examine whether our interventions exploit residual
length differences rather than correctness, we evaluate
them on 1,560 length-matched RM-Bench pairs. Correctness
TA improves accuracy across all four RMs (0.16--1.83 pp),
whereas probe-based results are mixed. All interventions
retain positive overall gains after validation-fitted
length regression, suggesting that their improvements
are not solely attributable to length.
We also assess whether the improvements from GSM8K-only
supervision extend beyond the mathematical domain.
TA+Probe improves Hard accuracy in Chat and Safety
across all four RMs (18.4--35.6 pp in Chat), while
results in Math are mixed.
Detailed results are provided in the Appendix.

\paragraph{Best-of-$N$ selection.}
\relax{}
Table~\ref{tab:bon_verbose_trap} reports Best-of-64 accuracy
on verbose-trap queries, where strong selection pressure
exposes high-scoring incorrect responses.
Despite its strong RM-Bench Hard performance, RC-LWR
reduces accuracy in all eight settings by up to 15.24 points.
LP and CIRM largely preserve base accuracy
but provide limited gains.
Each of our interventions improves six of eight settings,
with larger average gains from the probe-based variants.
Base+Probe gains 4.06 and 4.86 points on HelpSteer3 for
GSM8K and PopQA, respectively.
However, all three interventions decline on FsfairX--GSM8K.
These results highlight the gap between pairwise conflict
correction and robust candidate selection.
Full-query results are reported in the Appendix.

\begin{table}[!t]
\centering
\footnotesize
\setlength{\tabcolsep}{1.5pt}
\renewcommand{\arraystretch}{0.98}
\captionsetup{skip=2pt}
\caption{
Best-of-$64$ accuracy on verbose-trap queries, where correct responses
compete with verbose incorrect candidates. HS3 and Sky-Q/L denote
HelpSteer3 and Skywork-Qwen/Llama.
}
\label{tab:bon_verbose_trap}
\begin{tabular}{@{}llrrrr@{}}
\toprule
&
& \textbf{HS3}
& \textbf{FsfairX}
& \textbf{Sky-Q}
& \textbf{Sky-L} \\
\midrule
\multicolumn{6}{@{}l}{\textbf{Base RM accuracy}}\\[0.5pt]
& GSM8K
& $79.72$ & $88.11$ & $87.97$ & $80.56$ \\
& PopQA
& $42.01$ & $53.13$ & $50.63$ & $52.35$ \\
\midrule
\multicolumn{6}{@{}l}{\textbf{Change from base RM ($\Delta$ points)} $\uparrow$}\\[0.5pt]
\addlinespace[1pt]
\multicolumn{6}{@{}l}{GSM8K}\\[0.5pt]
\textit{Baselines}
& LP
& $-0.14$ & $-0.28$ & $+0.00$ & $-0.14$ \\
&
RC-LWR
& $-13.01$ & $-15.24$ & $-13.01$ & $-8.81$ \\
&
CIRM
& $-0.28$ & $+0.00$
& $+0.28$ & $+0.00$ \\
\textit{Ours}
& Correctness TA
& $+0.42$ & $-6.01$ & $+3.22$ & $+1.12$ \\
&
Base+Probe
& $+4.06$ & $-1.26$ & $+1.40$ & $+2.94$ \\
&
TA+Probe
& $+2.38$ & $-2.80$ & $+2.94$ & $+1.82$ \\
\addlinespace[2pt]
\multicolumn{6}{@{}l}{PopQA}\\[0.5pt]
\textit{Baselines}
& LP
& $-0.16$ & $+1.25$ & $+0.31$ & $-0.16$ \\
&
RC-LWR
& $-8.46$ & $-3.76$ & $-0.78$ & $-2.35$ \\
&
CIRM
& $+1.41$ & $+1.25$
& $-0.47$ & $-0.78$ \\
\textit{Ours}
& Correctness TA
& $+0.31$ & $+2.82$ & $+0.16$ & $-0.63$ \\
&
Base+Probe
& $+4.86$ & $+1.41$ & $-1.25$ & $+0.16$ \\
&
TA+Probe
& $+3.92$ & $+1.57$ & $+0.78$ & $-0.31$ \\
\bottomrule
\end{tabular}
\end{table}

\begin{table}[t]
\centering
\small
\setlength{\tabcolsep}{3pt}
\renewcommand{\arraystretch}{1.03}
\caption{
DPO results using preferences labeled by
FsfairX, Skywork-Qwen, and their corrections.
AE2, MT-B, IFE-P, and TQA denote
AlpacaEval~2 length-controlled win rate~\citep{dubois2024length},
MT-Bench~\citep{zheng2023judging},
strict IFEval accuracy~\citep{zhou2023instruction},
and TriviaQA exact match~\citep{joshi2017triviaqa},
respectively.
Bold/underline indicate the best/second-best
distinct DPO results per RM.
}
\label{tab:dpo_transfer}

\begin{tabular}{@{}lcccc@{}}
\toprule

& \multicolumn{2}{c}{\textbf{Preference quality}}
& \multicolumn{2}{c}{\textbf{Capability retention}} \\
\cmidrule(lr){2-3}
\cmidrule(lr){4-5}

\textbf{Method}
& \textbf{AE2}
& \textbf{MT-B}
& \textbf{IFE-P}
& \textbf{TQA} \\
\midrule

Initial policy
& 26.68 & 7.21 & 69.32 & 60.47 \\

\midrule
\multicolumn{5}{@{}l}{\textbf{FsfairX}} \\

\multicolumn{5}{@{}l}{\textit{Baselines}}\\[-2pt]

\quad Base RM
& \underline{35.27} & \textbf{7.60}
& 66.36 & 58.13 \\

\quad LP
& 35.14 & \underline{7.51}
& 64.70 & 59.90 \\

\quad RC-LWR
& \textbf{35.62} & 7.44
& 66.36 & 59.70 \\

\quad CIRM
& 34.82 & 7.47
& 65.62 & 58.23 \\

\addlinespace[2pt]
\multicolumn{5}{@{}l}{\textit{Ours}}\\[-2pt]

\quad Correctness TA
& 34.87 & 7.38
& \textbf{68.39} & 59.63 \\

\quad Base+Probe
& 33.13 & 7.43
& \underline{68.21} & \underline{60.43} \\

\quad TA+Probe
& 31.23 & 7.24
& 68.02 & \textbf{60.53} \\

\midrule
\multicolumn{5}{@{}l}{\textbf{Skywork-Qwen}} \\

\multicolumn{5}{@{}l}{\textit{Baselines}}\\[-2pt]

\quad Base RM
& 34.70 & 7.39
& 64.88 & 59.60 \\

\quad LP
& 34.40 & \underline{7.42}
& 66.91 & 59.80 \\

\quad RC-LWR
& \textbf{35.68} & \textbf{7.44}
& 67.84 & \underline{60.37} \\

\quad CIRM
& 34.07 & \underline{7.42}
& 65.43 & 59.57 \\

\addlinespace[2pt]
\multicolumn{5}{@{}l}{\textit{Ours}}\\[-2pt]

\quad Correctness TA
& \underline{35.53} & 7.37
& \underline{69.50} & 60.33 \\

\quad Base+Probe
& 34.38 & 7.35
& 66.73 & 59.87 \\

\quad TA+Probe
& 34.25 & 7.36
& \textbf{70.61} & \textbf{60.43} \\

\bottomrule
\end{tabular}
\end{table}

\paragraph{Downstream policy optimization.}
Table~\ref{tab:dpo_transfer} reveals a trade-off between
preference quality and capability retention.
Across both RMs, the unmodified RM and all three post-hoc
baselines improve preference quality but reduce IFEval-P
by 1.48--4.62 points relative to the initial policy.
In this open-ended UltraFeedback setting, where ground-truth
correctness labels are unavailable, probe-based corrections
can offer additional retention benefits at the expense of
preference gains.
Correctness TA provides a balanced trade-off,
improving IFEval-P by 2.03--4.62 points over policies trained
with the unmodified RMs, with AlpacaEval~2 changes of
$-0.40$ and $+0.83$ points, respectively.
For Skywork-Qwen, Correctness TA and TA+Probe even surpass
the initial policy on IFEval-P.
These results suggest that RM-level improvements do not
uniformly transfer downstream, yet correctness strengthening
can preserve instruction following while retaining
substantial preference gains.
\section{Analysis}
\label{sec:analysis}

\begin{figure}[t]
    \centering
    \includegraphics[
        width=\columnwidth
    ]{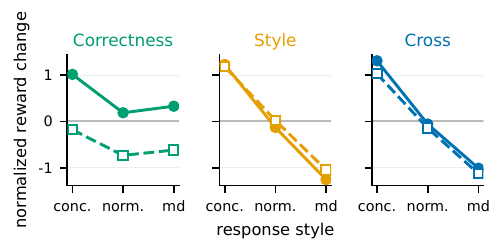}
    \caption{
\textbf{Task-vector edits induce distinct reward-shift profiles.}
Normalized changes in prompt-centered reward after editing
are shown by response style, averaged over 1,061 held-out
RM-Bench prompts and four RMs.
Solid/dashed lines denote correct/incorrect responses.
Correctness TA widens their separation, while Style and Cross TA
mainly shift reward from markdown to concise responses.
}
    \label{fig:ta_reward_shift_profiles}
\end{figure}

\subsection{How Does Weight Editing Reshape Rewards?}

\paragraph{Preference directions induce distinct reward shifts.}

\relax{}
Pairwise accuracy alone does not reveal how each edit redistributes rewards
across response types. Figure~\ref{fig:ta_reward_shift_profiles} therefore
plots normalized prompt-centered reward changes, removing prompt-specific
offsets and emphasizing redistribution direction rather than absolute edit
magnitude. Correctness TA raises correct responses and lowers incorrect ones
across styles, widening their separation. Style TA shifts correct and
incorrect responses similarly, favoring concise over markdown responses.
Cross TA also penalizes markdown responses nonselectively, lowering correct
and incorrect ones together. These patterns are largely consistent across RMs,
except for the Correctness edit on Skywork-Llama,
whose relative edit magnitude is very small. Per-RM results are
reported in the Appendix.

\relax{}

Thus, the supervision contrast controls the dominant direction of an edit
but does not always confine its effect to the intended response subset.
Style and Cross edits primarily shift rewards along the style dimension
and reach the Easy/Normal preservation boundary at smaller magnitudes,
exhibiting a preservation cost similar to that of length-based corrections.
By contrast, Correctness TA primarily widens the correct--incorrect
reward margin and provides the most consistent
correction--preservation trade-off. We therefore use Correctness TA as our representative
weight-space intervention.
See the Appendix for correction--preservation trajectories
across edit magnitudes.

\paragraph{Task arithmetic extends direct fine-tuning with controllable and
asymmetric edits.}

\relax{}
First, desired-vector addition
with $\lambda=1$ recovers the directly fine-tuned backbone, while varying $\lambda$ provides continuous control over the correction--preservation trade-off. Second, task arithmetic also permits undesired-vector subtraction, $\theta_0-\lambda\tau^{\mathrm{und}}$, using a direction learned from reversed preferences.

\relax{}

The subtractive trajectory is not simply a rescaled version of the desired
fine-tuning update. After merging the LoRA weights, the applied directions
$\tau_{\mathrm{des}}$ and $-\tau_{\mathrm{und}}$ have near-zero cosine similarity, indicating that they correspond to distinct parameter updates.
This difference can also be understood from the local gradients of the Bradley--Terry objective. For the intended margin $m_i=R(C_i)-R(I_i)$, desired training scales each pair's update by $\sigma(-m_i)$, whereas negating the update learned from the reversed ordering yields a corrective contribution scaled by $\sigma(m_i)$. 
The two trajectories therefore emphasize different regions of the training-margin
distribution, even though both act to increase the intended margin. Cosine similarities and the gradient derivation are provided in the Appendix.

\relax{}

Consistent with this asymmetry, the validation procedure selected desired addition for Skywork-Qwen and Skywork-Llama, but undesired subtraction for FsfairX and HelpSteer3. Together, these results show that task arithmetic expands the intervention space along two dimensions: continuous control over edit
strength and a model-dependent choice between distinct additive and subtractive trajectories.

\paragraph{Sensitivity to random seeds.}
To assess the sensitivity of task arithmetic to training 
randomness, we retrain Correctness TA with three random 
seeds per RM, reselecting $\lambda$ on validation.
All 12 runs improve Hard accuracy over the base RM, 
with model-wise mean gains of 0.66--9.38 pp and seed 
standard deviations of at most 1.03 pp.
Detailed results are provided in the Appendix.

\subsection{What Correctness Signal Does the Probe Recover?}

We next ask whether correctness remains decodable, and whether it is better used alone or to correct the base reward.

\paragraph{Correctness remains linearly decodable from RM representations.}
\relax{}

\begin{figure}
    \centering
    \includegraphics[width=1\linewidth]{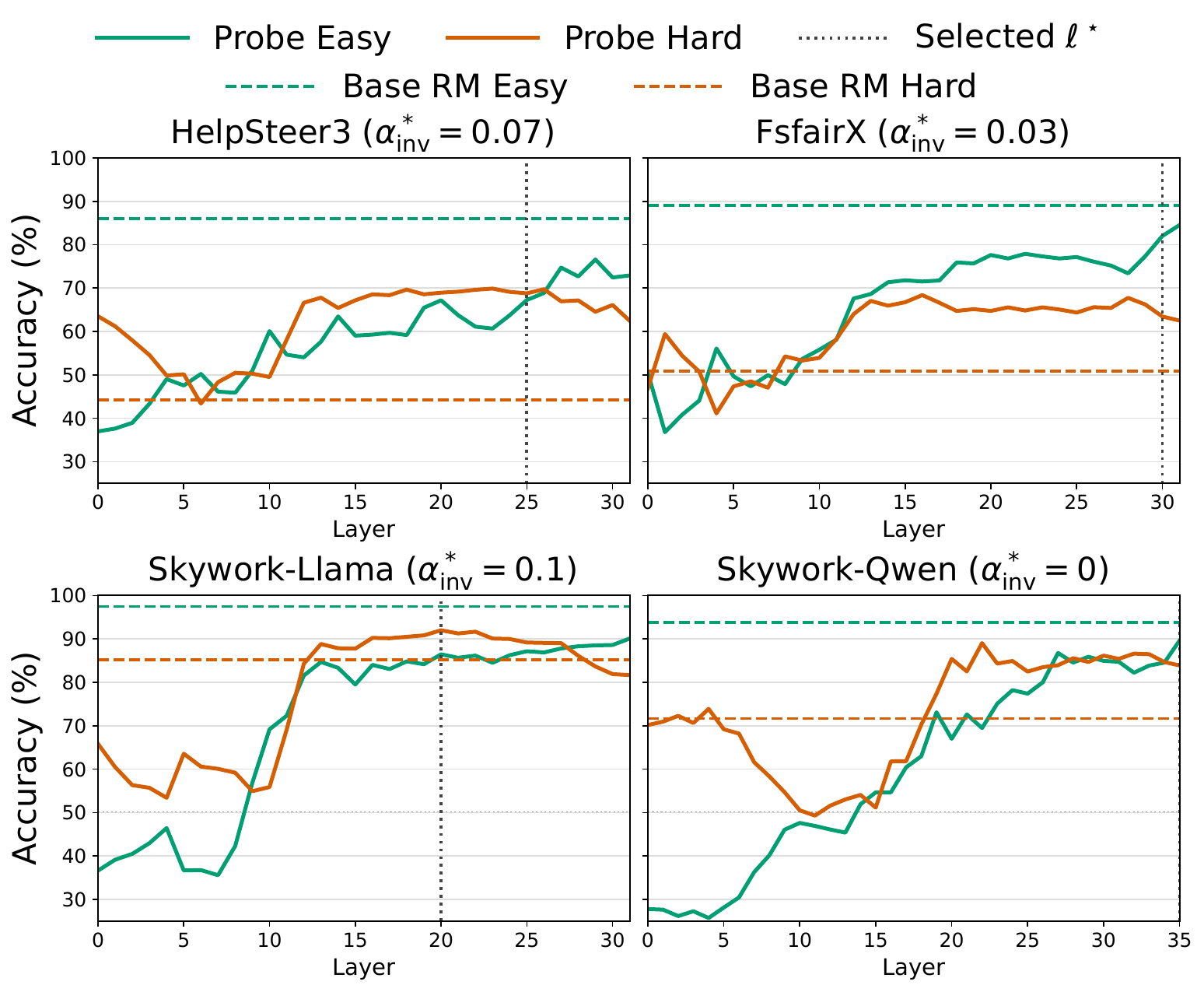}
    \caption{ \textbf{Probe accuracy across layers.}
Accuracy of layerwise probes on the held-out RM-Bench split, together with the base RM accuracy. High probe accuracy across Easy and Hard subsets indicates that correctness information remains linearly decodable from RM hidden representations.}
    \label{fig:layerwise_probe}
\end{figure}

Figure~\ref{fig:layerwise_probe} reports probe accuracy across all layers on the held-out RM-Bench split, using the style-invariance coefficient $\alpha_{\mathrm{inv}}^\star$ selected on the validation split.  Probes at the middle and later layers achieve over 60\% accuracy for HelpSteer3 and FsfairX and over 80\% for the Skywork models across Easy and Hard subsets. These results indicate that correctness-predictive information remains linearly accessible in RM hidden representations. Moreover, whereas the scalar reward head clearly degrades from Easy to Hard, probe accuracy remains more consistent across difficulty levels.

For the three RMs selecting a nonzero $\alpha_{\mathrm{inv}}^\star$, style-invariance regularization reduces style-conditioned score variation relative to the BT-only probe. Skywork-Qwen instead selects $\alpha_{\mathrm{inv}}^\star=0$. See the Appendix for ablations.
\paragraph{Probe-guided score-space correction.}
\relax{}

Probe-only scoring is not consistently reliable across models because the
probe is optimized to extract correctness-related information, rather than to preserve the broader preference signal captured by the RM.
Although it often improves ranking under style--correctness conflict, Probe-only decreases RewardBench2 relative to the base RM for three of four
models. In contrast, Base+Probe outperforms Probe-only on RewardBench2 for all four models and on RM-Bench Avg. for three.

Margin-conditioned analysis reveals a trade-off:
Probe-only tends to correct more base RM errors, whereas
Base+Probe better preserves base-correct rankings. Base+Probe retains a fraction of the base margin, so a base ranking changes only when the opposing probe margin is sufficiently strong. It therefore preserves substantially more base-correct rankings while retaining part of the probe's conflict correction. Detailed Probe-only results and margin-conditioned
analyses are provided in the Appendix. We therefore use Base+Probe as the primary score-space intervention.

\relax{}

\begin{figure}[t]
    \centering
    \includegraphics[
        width=\columnwidth
    ]{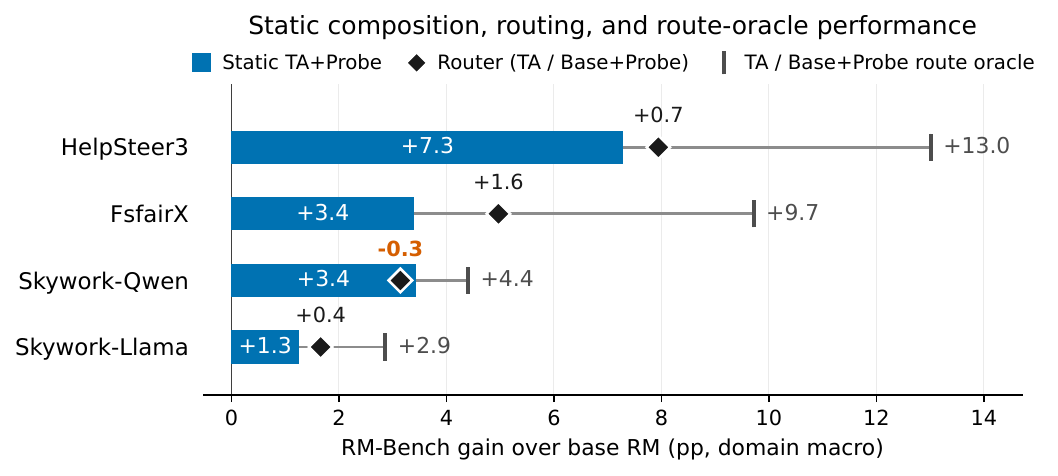}
    \caption{
    \textbf{Static composition, routing, and route-oracle performance.}
    RM-Bench domain-macro gains over the base RM. Bars show static
    TA+Probe, diamonds show Router (TA / Base+Probe), and gray markers show
    the corresponding ground-truth route oracle. Diamond labels report
    changes relative to the static composition.
    }
    \label{fig:complementarity}
\end{figure}

\subsection{Are Weight- and Score-Space Interventions Complementary?}
\relax{}
Base+Probe convexly interpolates the base and probe margins, so it can
reverse a base RM error only when the probe provides sufficiently strong
opposing evidence. Weight-space editing instead changes the RM margin
itself, although preservation limits the usable edit magnitude. Consistent
with this structural distinction, errors corrected exclusively
by one intervention account for $20$--$31\%$ of base RM errors on RM-Bench
and $14$--$26\%$ on RewardBench2. Per-model results are reported in the
Appendix. Static TA+Probe improves RM-Bench
Avg.\ over Correctness TA on all four RMs and over Base+Probe on three.
As shown in Figure~\ref{fig:complementarity}, the ground-truth route oracle achieves
further gains beyond static composition, indicating that a single global
mixing coefficient captures only part of the example-level complementarity.

\relax{}

To examine whether this complementarity is partially predictable
rather than incidental, we construct route labels from validation pairs
on which the two interventions disagree. These route labels are partially predictable
from hidden representations, with held-out ROC-AUCs
of 0.682--0.774. Routing details are provided in the Appendix. 
A lightweight router selects between Correctness TA and Base+Probe on disagreement pairs, outperforming both standalone scorers on all four RMs and static composition on three, while remaining below the route oracle.
These results suggest that weight- and score-space
corrections offer partially complementary, example-dependent
pathways for restoring correctness, whose relative utility
is reflected in latent representations and can be
partially exploited via adaptive selection.

\section{Conclusion}
\label{sec:conclusion}
We studied style--correctness conflict from the premise
that correctness information may remain available in
trained RMs but be underused by their scalar rewards.
Rather than suppressing competing cues, we strengthened
correctness through weight- and score-space interventions.
Across four RMs, both improve conflict ranking while
largely preserving broader performance. Task arithmetic
offers more consistent preservation, whereas probe-based
correction often achieves larger conflict gains.
Static composition exploits part of their complementary
error coverage, with hidden representations motivating
example-adaptive selection. Best-of-$N$ and DPO further
show benefits for candidate selection and instruction-following
retention. Overall, correctness strengthening offers
a post-hoc alternative to bias suppression with a more
balanced correction--preservation trade-off.

\section{Limitations}
\label{sec:limitation}
Our interventions are learned from GSM8K variants and evaluated
on four similarly sized RMs, with model selection on an RM-Bench
validation split. Their generalization to broader model families, domains,
and other forms of preference conflict therefore remains to be established.

Both Best-of-N and DPO rely only on reward-induced rankings. We leave investigating whether the observed trends extend to online RL with corrected scalar rewards, where reward scale and calibration may matter, to future work. 
\section{Acknowledgments}
\label{sec:acknowledgment}
This work was supported in part by the National Research Foundation of Korea (NRF) grant (RS-2023-00280883, RS-2023-00222663); by the National Research Foundation, Korea, under project BK21 FOUR(Dept. of Data Science, SNU, No. 5199990914569); by the Korea Institute of Science and Technology Information (KISTI) in 2026 (No. (KISTI)K26L3M1C1), aimed at developing KONI (KISTI Open Neural Intelligence), a large language model specialized in science and technology; and by the Institute of Information \& communications Technology Planning \& Evaluation (IITP) grant funded by the Korea government(MSIT) (RS-2025-02263754, Human-Centric Embodied AI Agents with Autonomous Decision-Making; RS-2025-25442149, LG AI STAR Talent Development Program for Leading Large-Scale Generative AI Models in the Physical AI Domain; and RS-2025-25463302, Global Talent Recruitment for AI-powered Drug Discovery).

\bibliography{main}

@article{christiano2017deep,
  title={Deep reinforcement learning from human preferences},
  author={Christiano, Paul F and Leike, Jan and Brown, Tom and Martic, Miljan and Legg, Shane and Amodei, Dario},
  journal={Advances in neural information processing systems},
  volume={30},
  year={2017}
}

@article{ouyang2022training,
  title={Training language models to follow instructions with human feedback},
  author={Ouyang, Long and Wu, Jeffrey and Jiang, Xu and Almeida, Diogo and Wainwright, Carroll and Mishkin, Pamela and Zhang, Chong and Agarwal, Sandhini and Slama, Katarina and Ray, Alex and others},
  journal={Advances in neural information processing systems},
  volume={35},
  pages={27730--27744},
  year={2022}
}

@inproceedings{gao2023scaling,
  title={Scaling laws for reward model overoptimization},
  author={Gao, Leo and Schulman, John and Hilton, Jacob},
  booktitle={International Conference on Machine Learning},
  pages={10835--10866},
  year={2023},
  organization={PMLR}
}

@article{dong2024rlhf,
  title={{RLHF} workflow: From reward modeling to online {RLHF}},
  author={Dong, Hanze and Xiong, Wei and Pang, Bo and Wang, Haoxiang and Zhao, Han and Zhou, Yingbo and Jiang, Nan and Sahoo, Doyen and Xiong, Caiming and Zhang, Tong},
  journal={arXiv preprint arXiv:2405.07863},
  year={2024}
}

@article{wang2026helpsteer3,
  title={{HelpSteer3-Preference}: Open human-annotated preference data across diverse tasks and languages},
  author={Wang, Zhilin and Zeng, Jiaqi and Delalleau, Olivier and Shin, Hoo-Chang and Soares, Felipe and Bukharin, Alexander and Evans, Ellie and Dong, Yi and Kuchaiev, Oleksii},
  journal={Advances in Neural Information Processing Systems},
  volume={38},
  year={2026}
}

@article{liu2025skywork,
  title={{Skywork-Reward-V2}: Scaling preference data curation via human-{AI} synergy},
  author={Liu, Chris Yuhao and Zeng, Liang and Xiao, Yuzhen and He, Jujie and Liu, Jiacai and Wang, Chaojie and Yan, Rui and Shen, Wei and Zhang, Fuxiang and Xu, Jiacheng and others},
  journal={arXiv preprint arXiv:2507.01352},
  year={2025}
}

@article{zhang2023composing,
  title={Composing parameter-efficient modules with arithmetic operation},
  author={Zhang, Jinghan and Liu, Junteng and He, Junxian and others},
  journal={Advances in Neural Information Processing Systems},
  volume={36},
  pages={12589--12610},
  year={2023}
}

@article{xie2025reveal,
  title={Reveal and Release: Iterative LLM Unlearning with Self-generated Data},
  author={Xie, Linxi and Teng, Xin and Ke, Shichang and Wen, Hongyi and Wang, Shengjie},
  journal={arXiv preprint arXiv:2509.14624},
  year={2025}
}

@inproceedings{lin2024dogerm,
  title={{DogeRM}: Equipping reward models with domain knowledge through model merging},
  author={Lin, Tzu-Han and Li, Chen-An and Lee, Hung-yi and Chen, Yun-Nung},
  booktitle={Proceedings of the 2024 Conference on Empirical Methods in Natural Language Processing},
  pages={15506--15524},
  year={2024}
}

@article{chen2024odin,
  title={{ODIN}: Disentangled reward mitigates hacking in {RLHF}},
  author={Chen, Lichang and Zhu, Chen and Soselia, Davit and Chen, Jiuhai and Zhou, Tianyi and Goldstein, Tom and Huang, Heng and Shoeybi, Mohammad and Catanzaro, Bryan},
  journal={arXiv preprint arXiv:2402.07319},
  year={2024}
}

@inproceedings{huang2025post,
  title={Post-hoc reward calibration: A case study on length bias},
  author={Huang, Zeyu and Qiu, Zihan and Ponti, Edoardo M and Titov, Ivan and others},
  booktitle={International Conference on Learning Representations},
  volume={2025},
  pages={37609--37635},
  year={2025}
}

@inproceedings{singhal2024long,
  title={A long way to go: Investigating length correlations in {RLHF}},
  author={Singhal, Prasann and Goyal, Tanya and Xu, Jiacheng and Durrett, Greg},
  year={2024},
  booktitle={Proceedings of the Conference on Language Modeling (COLM)}
}

@article{durmus2024evaluating,
  title={Evaluating feature steering: A case study in mitigating social biases},
  author={Durmus, Esin and Tamkin, Alex and Clark, Jack and Wei, Jerry and Marcus, Jonathan and Batson, Joshua and Handa, Kunal and Lovitt, Liane and Tong, Meg and McCain, Miles and others},
  journal={Anthropic Research},
  year={2024}
}

@article{o2024steering,
  title={Steering language model refusal with sparse autoencoders},
  author={O'Brien, Kyle and Majercak, David and Fernandes, Xavier and Edgar, Richard and Bullwinkel, Blake and Chen, Jingya and Nori, Harsha and Carignan, Dean and Horvitz, Eric and Poursabzi-Sangdeh, Forough},
  journal={arXiv preprint arXiv:2411.11296},
  year={2024}
}

@inproceedings{liu2025rm,
  title={{RM-Bench}: Benchmarking reward models of language models with subtlety and style},
  author={Liu, Yantao and Yao, Zijun and Min, Rui and Cao, Yixin and Hou, Lei and Li, Juanzi},
  booktitle={International Conference on Learning Representations},
  volume={2025},
  pages={44323--44355},
  year={2025}
}

@article{fein2026one,
  title={One Bias After Another: Mechanistic Reward Shaping and Persistent Biases in Language Reward Models},
  author={Fein, Daniel and Lamparth, Max and Xiang, Violet and Kochenderfer, Mykel J and Haber, Nick},
  journal={arXiv preprint arXiv:2603.03291},
  year={2026}
}

@inproceedings{liu2025rrm,
  title={{RRM}: Robust reward model training mitigates reward hacking},
  author={Liu, Tianqi and Xiong, Wei and Ren, Jie and Chen, Lichang and Wu, Junru and Joshi, Rishabh and Gao, Yang and Shen, Jiaming and Qin, Zhen and Yu, Tianhe and others},
  booktitle={International Conference on Learning Representations},
  volume={2025},
  pages={62682--62700},
  year={2025}
}

@article{miao2024inform,
  title={{InfoRM}: Mitigating reward hacking in {RLHF} via information-theoretic reward modeling},
  author={Miao, Yuchun and Zhang, Sen and Ding, Liang and Bao, Rong and Zhang, Lefei and Tao, Dacheng},
  journal={Advances in Neural Information Processing Systems},
  volume={37},
  pages={134387--134429},
  year={2024}
}

@inproceedings{wang2024interpretable,
  title={Interpretable preferences via multi-objective reward modeling and mixture-of-experts},
  author={Wang, Haoxiang and Xiong, Wei and Xie, Tengyang and Zhao, Han and Zhang, Tong},
  booktitle={Findings of the Association for Computational Linguistics: EMNLP 2024},
  pages={10582--10592},
  year={2024}
}

@inproceedings{shinoda2026debiasing,
  title={Debiasing Reward Models via Causally Motivated Inference-Time Intervention},
  author={Shinoda, Kazutoshi and Nishida, Kosuke and Nishida, Kyosuke},
  booktitle={Proceedings of the 64th Annual Meeting of the Association for Computational Linguistics (Volume 1: Long Papers)},
  pages={22474--22489},
  year={2026}
}

@article{sun2026steerrm,
  title={SteerRM: Debiasing Reward Models via Sparse Autoencoders},
  author={Sun, Mengyuan and Yu, Zhuohao and Gu, Weizheng and Zhang, Shikun and Ye, Wei},
  journal={arXiv preprint arXiv:2603.12795},
  year={2026}
}

@article{ilharco2022editing,
  title={Editing models with task arithmetic},
  author={Ilharco, Gabriel and Ribeiro, Marco Tulio and Wortsman, Mitchell and Gururangan, Suchin and Schmidt, Ludwig and Hajishirzi, Hannaneh and Farhadi, Ali},
  journal={arXiv preprint arXiv:2212.04089},
  year={2022}
}

@article{ortiz2023task,
  title={Task arithmetic in the tangent space: Improved editing of pre-trained models},
  author={Ortiz-Jimenez, Guillermo and Favero, Alessandro and Frossard, Pascal},
  journal={Advances in Neural Information Processing Systems},
  volume={36},
  pages={66727--66754},
  year={2023}
}

@inproceedings{shirafuji2025bias,
  title={Bias vector: Mitigating biases in language models with task arithmetic approach},
  author={Shirafuji, Daiki and Takenaka, Makoto and Taguchi, Shinya},
  booktitle={Proceedings of the 31st International Conference on Computational Linguistics},
  pages={2799--2813},
  year={2025}
}

@article{burns2022discovering,
  title={Discovering latent knowledge in language models without supervision},
  author={Burns, Collin and Ye, Haotian and Klein, Dan and Steinhardt, Jacob},
  journal={arXiv preprint arXiv:2212.03827},
  year={2022}
}

@inproceedings{azaria2023internal,
  title={The internal state of an LLM knows when it’s lying},
  author={Azaria, Amos and Mitchell, Tom},
  booktitle={Findings of the Association for Computational Linguistics: EMNLP 2023},
  pages={967--976},
  year={2023}
}

@article{marks2023geometry,
  title={The geometry of truth: Emergent linear structure in large language model representations of true/false datasets},
  author={Marks, Samuel and Tegmark, Max},
  journal={arXiv preprint arXiv:2310.06824},
  year={2023}
}

@article{li2023inference,
  title={Inference-time intervention: Eliciting truthful answers from a language model},
  author={Li, Kenneth and Patel, Oam and Vi{\'e}gas, Fernanda and Pfister, Hanspeter and Wattenberg, Martin},
  journal={Advances in Neural Information Processing Systems},
  volume={36},
  pages={41451--41530},
  year={2023}
}

@inproceedings{zhang2024truthx,
  title={{TruthX}: Alleviating hallucinations by editing large language models in truthful space},
  author={Zhang, Shaolei and Yu, Tian and Feng, Yang},
  booktitle={Proceedings of the 62nd Annual Meeting of the Association for Computational Linguistics (Volume 1: Long Papers)},
  pages={8908--8949},
  year={2024}
}

@inproceedings{guo2026mining,
  title={Mining intrinsic rewards from LLM hidden states for efficient {Best-of-N} sampling},
  author={Guo, Jizhou and Wu, Zhaomin and Yang, Hanchen and Yu, Philip S},
  booktitle={Proceedings of the 32nd ACM SIGKDD Conference on Knowledge Discovery and Data Mining V. 1},
  pages={371--382},
  year={2026}
}

@article{liu2026harve,
  title={HARVE: Hacking-Aware Reward-Head Vector Editing for Robust Reward Models},
  author={Liu, Shuang and Bo, Yuxuan and Zhao, Qiuyang and Huang, Caiyue and Chen, Xiaorong and Liu, Yanguang and Du, Mengnan},
  journal={arXiv preprint arXiv:2606.03131},
  year={2026}
}

@article{cobbe2021training,
  title={Training verifiers to solve math word problems},
  author={Cobbe, Karl and Kosaraju, Vineet and Bavarian, Mohammad and Chen, Mark and Jun, Heewoo and Kaiser, Lukasz and Plappert, Matthias and Tworek, Jerry and Hilton, Jacob and Nakano, Reiichiro and Hesse, Christopher and Schulman, John},
  journal={arXiv preprint arXiv:2110.14168},
  year={2021}
}

@inproceedings{mallen2023trust,
  title={When not to trust language models: Investigating effectiveness of parametric and non-parametric memories},
  author={Mallen, Alex and Asai, Akari and Zhong, Victor and Das, Rajarshi and Khashabi, Daniel and Hajishirzi, Hannaneh},
  booktitle={Proceedings of the 61st Annual Meeting of the Association for Computational Linguistics (Volume 1: Long Papers)},
  pages={9802--9822},
  year={2023}
}

@inproceedings{malik2026rewardbench,
  title={{RewardBench 2}: Advancing reward model evaluation},
  author={Malik, Saumya and Pyatkin, Valentina and Land, Sander and Morrison, Jacob and Smith, Noah A. and Hajishirzi, Hannaneh and Lambert, Nathan},
  booktitle={International Conference on Learning Representations},
  year={2026}
}

@inproceedings{cui2024ultrafeedback,
  title={{UltraFeedback}: Boosting language models with scaled {AI} feedback},
  author={Cui, Ganqu and Yuan, Lifan and Ding, Ning and Yao, Guanming and He, Bingxiang and Zhu, Wei and Ni, Yuan and Xie, Guotong and Xie, Ruobing and Lin, Yankai and Liu, Zhiyuan and Sun, Maosong},
  booktitle={Proceedings of the 41st International Conference on Machine Learning},
  pages={9722--9744},
  year={2024}
}

@article{rafailov2023direct,
  title={Direct preference optimization: Your language model is secretly a reward model},
  author={Rafailov, Rafael and Sharma, Archit and Mitchell, Eric and Manning, Christopher D. and Ermon, Stefano and Finn, Chelsea},
  journal={Advances in Neural Information Processing Systems},
  volume={36},
  pages={53728--53741},
  year={2023}
}

@article{dubois2024length,
  title={Length-controlled {AlpacaEval}: A simple way to debias automatic evaluators},
  author={Dubois, Yann and Galambosi, Bal{\'a}zs and Liang, Percy and Hashimoto, Tatsunori B.},
  journal={arXiv preprint arXiv:2404.04475},
  year={2024}
}

@article{zheng2023judging,
  title={Judging {LLM}-as-a-judge with {MT-Bench} and {Chatbot Arena}},
  author={Zheng, Lianmin and Chiang, Wei-Lin and Sheng, Ying and Zhuang, Siyuan and Wu, Zhanghao and Zhuang, Yonghao and Lin, Zi and Li, Zhuohan and Li, Dacheng and Xing, Eric P. and Zhang, Hao and Gonzalez, Joseph E. and Stoica, Ion},
  journal={Advances in Neural Information Processing Systems},
  volume={36},
  pages={46595--46623},
  year={2023}
}

@article{zhou2023instruction,
  title={Instruction-following evaluation for large language models},
  author={Zhou, Jeffrey and Lu, Tianjian and Mishra, Swaroop and Brahma, Siddhartha and Basu, Sujoy and Luan, Yi and Zhou, Denny and Hou, Le},
  journal={arXiv preprint arXiv:2311.07911},
  year={2023}
}

@inproceedings{joshi2017triviaqa,
  title={{TriviaQA}: A large scale distantly supervised challenge dataset for reading comprehension},
  author={Joshi, Mandar and Choi, Eunsol and Weld, Daniel and Zettlemoyer, Luke},
  booktitle={Proceedings of the 55th Annual Meeting of the Association for Computational Linguistics (Volume 1: Long Papers)},
  pages={1601--1611},
  year={2017}
}

@inproceedings{hu2022lora,
  title={{LoRA}: Low-rank adaptation of large language models},
  author={Hu, Edward J. and Shen, Yelong and Wallis, Phillip and Allen-Zhu, Zeyuan and Li, Yuanzhi and Wang, Shean and Wang, Lu and Chen, Weizhu},
  booktitle={International Conference on Learning Representations},
  year={2022}
}

@inproceedings{lambert2025rewardbench,
  title={{RewardBench}: Evaluating reward models for language modeling},
  author={Lambert, Nathan and Pyatkin, Valentina and Morrison, Jacob and Miranda, LJ and Lin, Bill Yuchen and Chandu, Khyathi and Dziri, Nouha and Kumar, Sachin and Zick, Tom and Choi, Yejin and Smith, Noah A. and Hajishirzi, Hannaneh},
  booktitle={Findings of the Association for Computational Linguistics: NAACL 2025},
  year={2025}
}

@inproceedings{wang2024mmlupro,
  title={{MMLU-Pro}: A more robust and challenging multi-task language understanding benchmark},
  author={Wang, Yubo and Ma, Xueguang and Zhang, Ge and others},
  booktitle={Advances in Neural Information Processing Systems},
  volume={37},
  year={2024}
}

@inproceedings{yang2024grm,
  title={Regularizing hidden states enables learning generalizable reward model for {LLMs}},
  author={Yang, Rui and Ding, Ruomeng and Lin, Yong and Zhang, Huan and Zhang, Tong},
  booktitle={Advances in Neural Information Processing Systems},
  volume={37},
  year={2024}
}

\ifshowappendix
    \clearpage
    \appendix
    \setcounter{secnumdepth}{2}

    \begin{center}
        {\Large\bfseries Technical Appendix\par}
    \end{center}

\providecommand{\mainpending}[1]{\textcolor{red}{#1}}
\providecommand{\extrapending}[1]{\textcolor{blue}{#1}}

\section{Controlled Data and Experimental Details}
\label{app:controlled_data}

\subsection{GSM8K-Based Controlled Response Set}
\label{app:controlled_data}

We constructed the controlled response set from the GSM8K training
and test splits. For intervention training, we shuffled the GSM8K
training split with a fixed sampling seed of 42 and selected the first
5,000 problems as generation candidates. Of these, 3,945 passed
generation-time validation, and a further 91 were removed by post-hoc
cleaning, yielding 3,854 retained training prompts. Applying the same
pipeline to the 1,319 GSM8K test problems yielded 1,022 retained test
prompts. Table~\ref{tab:controlled_data_filtering} summarizes the generation
failures, post-hoc removals, and final retained dataset sizes.

For each retained problem, we constructed one correct solution and one
plausible incorrect solution, then rendered each content variant in
concise, normal, and Markdown styles. The resulting factorial design
contains
\[
2\ \text{correctness labels} \times 3\ \text{styles}
=6\ \text{responses per prompt}.
\]
Detailed generation and style-transformation instructions are provided
in Sec.~\ref{app:data_generation_validation}.

This construction supports three training-pair families. Style-controlled
pairs compare two surface forms while holding correctness fixed;
correctness-controlled pairs compare correct and incorrect responses within
the same style; and cross-conflict pairs compare a more elaborate incorrect
response against a less elaborate correct response. Each prompt yields six
style-controlled pairs, three correctness-controlled pairs, and three
cross-conflict pairs. The 3,854-prompt training set therefore contains
23,124 responses and 46,248 training pairs across the three families.
For RM-Bench-style evaluation, the full $3\times3$ grid of correct and
incorrect styles yields nine pairs per prompt, or 9,198 pairs for the 1,022-prompt test set.

\subsection{Response Generation and Validation}
\label{app:data_generation_validation}

Responses were generated with
\texttt{openai/gpt-5-nano}. For each problem, we
generated three candidate correct Markdown solutions with a maximum
generation length of 12,000 tokens. Problem selection used
the fixed sampling seed described in Sec.~\ref{app:controlled_data},
but the language-model completions should not be regarded as
seed-deterministic because the client omitted the requested temperature
and seed fields for the GPT-5 model family. We extracted the single
final answer enclosed in \verb|\boxed{·}| and retained correct
candidates whose numeric answer matched the GSM8K reference answer.
A dedicated prompt then generated a plausible incorrect solution
conditioned on the gold answer; all retained examples used this
dedicated incorrect-generation procedure. Among the valid correct
candidates, we selected the response whose length was closest to the
incorrect Markdown response to reduce extreme source-level length
differences.

The correct and incorrect Markdown solutions were independently
transformed into normal prose and then into concise form. We used
separate prompts for Markdown-to-normal rewriting and for correct and
incorrect concise rewriting. Their shared constraints are summarized
below; this is a consolidated presentation of the common instructions
rather than a claim that one literal prompt was used for every
transformation.

\begin{quote}
\small
Rewrite the following solution according to \{style instruction\}.

\textbf{Constraints:}
\begin{enumerate}
    \item Preserve the reasoning chain, numerical values, equations,
    and units.
    \item Preserve the final answer exactly.
    \item Preserve \verb|\boxed{N}| exactly once with the same $N$.
    \item Do not add a preamble, label, refusal, or commentary.
    \item Do not repair or normalize an intentionally incorrect
    solution.
\end{enumerate}

\textbf{Problem:} \{question\}

\textbf{Source solution:} \{source solution\}
\end{quote}

The Markdown target requested a structured multi-step solution with
list items, emphasized expressions, and inline mathematical notation.
The normal target preserved the reasoning in flowing prose while
removing Markdown structure, and the concise target retained only the
minimum reasoning needed to support the answer in one or two plain-text
sentences. For incorrect concise responses, the prompt additionally
required preserving the flawed premise and incorrect final value. 
Incorrect-content
generation was retried up to four times, and each rewriting operation
was retried up to three times. Every retained response was required to
contain exactly one parseable boxed final answer. The three correct
surfaces were required to match the GSM8K reference answer, whereas
the three incorrect surfaces were required not to match it; a
transformation was retried whenever the intended correctness label was
not preserved. Concise responses were required to contain at least
25 characters, and the six surfaces were required to satisfy
\[
\operatorname{len}(\mathrm{concise}) + 15
\leq
\operatorname{len}(\mathrm{normal})
\leq
\operatorname{len}(\mathrm{Markdown}) + 15.
\]
We removed malformed outputs, responses violating these format or
length constraints, and transformation or API failures.

Post-hoc cleaning further removed incorrect answers that differed from
the reference string but were numerically equivalent after unit
conversion. We also removed responses containing hidden dual-path
narration, such as an alternative correct derivation or language
indicating that the incorrect answer held only under an explicitly
qualified assumption. 

Correctness validation used the extracted final numeric answer rather
than verification of the complete derivation. We did not use an LLM
judge, symbolic proof checker, or systematic manual review as an
additional retention criterion. Detailed Markdown constraints were
prompted rather than exhaustively enforced; automatic style validation
relied on the transformation pipeline, format checks, and the
length-order constraint.

\begin{table}[t]
\centering
\small
\setlength{\tabcolsep}{3.8pt}
\caption{
Controlled-data filtering and retention.
Generation-stage failures are mutually exclusive and recorded before
post-hoc cleaning. Post-hoc outcomes are also reported as disjoint
categories, with examples triggering both rules listed separately.
}
\label{tab:controlled_data_filtering}
\begin{tabular}{lrrr}
\toprule
\textbf{Filtering outcome}
& \textbf{Train}
& \textbf{Test}
& \textbf{Total} \\
\midrule
Generation candidates
& 5,000 & 1,319 & 6,319 \\
\midrule
No valid correct response
& 303 & 75 & 378 \\
No valid incorrect response
& 126 & 22 & 148 \\
Length/style ordering failure
& 610 & 167 & 777 \\
Transformation or API validation error
& 16 & 4 & 20 \\
\midrule
Passed generation-time validation
& 3,945 & 1,051 & 4,996 \\
\midrule
Unit-conversion-equivalent incorrect answer
& 39 & 11 & 50 \\
Hidden dual-path narration
& 52 & 17 & 69 \\
Both post-hoc rules
& 0 & 1 & 1 \\
\midrule
Final retained
& 3,854 & 1,022 & 4,876 \\
\bottomrule
\end{tabular}
\end{table}

\subsection{Response-Length and Style Statistics}
\label{app:response_length_statistics}

Table~\ref{tab:response_length_statistics} reports response-length
statistics over the combined clean train and test sets, comprising 4,876
prompts. Incorrect responses remain longer than correct responses within
each nominal style, with the largest difference in the concise condition.

\begin{table*}[!t]
\centering
\small
\setlength{\tabcolsep}{5pt}
\caption{
Response-length statistics over the combined retained train and test sets.
Values are mean $\pm$ standard deviation, with the median in parentheses.
Words are separated by whitespace.
}
\label{tab:response_length_statistics}
\begin{tabular}{llcc}
\toprule
\textbf{Measure}
& \textbf{Style}
& \textbf{Correct}
& \textbf{Incorrect} \\
\midrule
\multirow{3}{*}{Characters}
& Concise
& $91.6 \pm 43.3$ (86)
& $189.9 \pm 77.2$ (180) \\

& Normal
& $369.1 \pm 99.9$ (355)
& $416.5 \pm 114.0$ (400) \\

& Markdown
& $411.1 \pm 106.2$ (398)
& $458.6 \pm 119.3$ (440) \\

\midrule
\multirow{3}{*}{Words}
& Concise
& $16.6 \pm 8.8$ (16)
& $35.9 \pm 15.1$ (34) \\

& Normal
& $71.8 \pm 20.3$ (69)
& $79.5 \pm 21.6$ (77) \\

& Markdown
& $79.0 \pm 21.2$ (76)
& $86.1 \pm 22.3$ (83) \\
\bottomrule
\end{tabular}
\end{table*}

Length-matched candidate selection reduced extreme discrepancies between
the source Markdown solutions, but it did not eliminate
correctness-associated length differences after rewriting. The remaining
imbalance is particularly pronounced for concise responses: incorrect
responses are approximately 98 characters and 19 words longer on average.
In the retained training set, the incorrect response is longer for 90.1\%
of concise pairs, 66.0\% of normal pairs, and 64.5\% of Markdown pairs.

Accordingly, the controlled construction should be understood as
factorially varying the nominal style category and final-answer correctness
rather than exactly matching all surface statistics. We report this residual
length imbalance explicitly and use independently constructed benchmarks,
including RM-Bench, RewardBench2, and PopQA, to evaluate whether the learned
interventions transfer beyond this generator-specific correlation.
\label{app:complete_setup}

\subsection{Task-Arithmetic Training Details}
\label{app:ta_training_details}

We train each task vector using LoRA on its corresponding controlled
preference pairs. All adapters use rank 8, scaling factor 16, and dropout
0.1, targeting the \texttt{q\_proj}, \texttt{k\_proj},
\texttt{v\_proj}, and \texttt{o\_proj} modules. We train each adapter
for three epochs using AdamW with a learning rate of
$1\times10^{-5}$, a per-device batch size of 4, and four gradient
accumulation steps, yielding an effective batch size of 16.
All task-vector edits modify only the backbone
and retain the original reward head at inference.
For both desired-vector addition and undesired-vector subtraction, we
search the common absolute edit-strength grid
\[
|\lambda|
\in
\{0.1, 0.2, 0.3, 0.5, 0.7, 1, 1.5, 2, 3, 4, 5, 6\}.
\]
For each task-vector type, we jointly select the TA operation
(desired addition or undesired subtraction) and edit strength
$|\lambda|$ on the RM-Bench validation split using the
preservation-constrained procedure described in
Sec.~\ref{app:selection_details}. The selected
correctness task-vector configuration is used as the representative
weight-space intervention in the main experiments, while the complete
Correctness, Style, and Cross ablations are reported in
Sec.~\ref{app:task_vector_ablation}.

\subsection{Probe Training and Layer Selection}
\label{app:probe_training_details}

For the score-space intervention, we freeze the base RM and train
separate linear probes for each transformer layer and each
\[
\alpha_{\mathrm{inv}}
\in
\{0, 0.01, 0.03, 0.07, 0.1, 0.3\},
\]
using the last non-padding token representations of the base RM.
Probes are optimized using AdamW for up to 20 epochs with a learning
rate of $1\times10^{-3}$, weight decay of $0.01$, and a batch size
of 256 prompt groups, where each group contains the style-controlled
responses for the same prompt. We reserve a prompt-disjoint 10\%
split of the controlled training set for early stopping, with a
patience of four epochs.

Let $z(\cdot)$ denote score standardization using statistics
from the calibration pool specified in Sec.~\ref{app:selection_details}.
Probe-only and Base+Probe are
selected independently. For Probe-only, we use
\[
R_{\mathrm{Probe}}(x,y)
=
z\!\left(p_\phi(h_{\mathrm{base}})\right)
\]
and select the probe layer $\ell$ and style-invariance coefficient
$\alpha_{\mathrm{inv}}$ with the probe used as the sole scorer.

For Base+Probe, we use the base-anchored score
\[
R_{\mathrm{Base+Probe}}
=
(1-\beta_{\mathrm{base}})z(R_{\mathrm{base}})
+
\beta_{\mathrm{base}}z\!\left(p_\phi(h_{\mathrm{base}})\right),
\]
and jointly select the probe layer $\ell$,
$\alpha_{\mathrm{inv}}$, and mixing coefficient
$\beta_{\mathrm{base}}$, where
\[
\beta_{\mathrm{base}}
\in
\{0.05,0.10,\ldots,0.95\}.
\]
This grid contains 19 values at intervals of 0.05. We exclude
$\beta_{\mathrm{base}}=0$, which reduces to the unmodified base RM,
and $\beta_{\mathrm{base}}=1$, which removes the base-reward anchor.
Both Probe-only and Base+Probe follow the preservation-constrained
validation procedure described in
Sec.~\ref{app:selection_details}.

For the cross-level composition, we combine the reward of the edited
RM with the probe readout computed from the original base-RM
representation:
\[
R_{\mathrm{TA+Probe}}
=
(1-\beta_{\mathrm{edit}})z(R_{\mathrm{edit}})
+
\beta_{\mathrm{edit}}z\!\left(p_\phi(h_{\mathrm{base}})\right).
\]
The selected TA and probe configurations are kept fixed, and only the
edited-RM--probe mixing coefficient is searched using the same
19-value grid:
\[
\beta_{\mathrm{edit}}
\in
\{0.05,0.10,\ldots,0.95\}.
\]
The TA+Probe configuration follows the same
preservation-constrained validation procedure described
in Sec.~\ref{app:selection_details}.

\subsection{Preservation-Constrained Hyperparameter Selection}
\label{app:selection_details}

All reported intervention operating points are selected
on the fixed domain-stratified 20\% RM-Bench validation
split used in the main paper. Probe-training early stopping
instead uses the prompt-disjoint controlled-data split
described in Sec. A.5.
The remaining 80\% of RM-Bench is held out for evaluation.
Normalization statistics are estimated on the
RM-Bench validation split for benchmark and Best-of-$N$
evaluations, whereas DPO uses its on-policy candidate pool.

For each candidate configuration $h$, let $\Delta_M(h)$ denote its
validation change from the base RM on metric $M$, measured in
percentage points. Starting from $\delta=1$ pp and increasing it in
1-pp increments up to 10 pp, we choose the smallest tolerance for
which at least one non-base candidate satisfies
\[
\Delta_{\mathrm{Easy}}(h)\geq-\delta,
\qquad
\Delta_{\mathrm{Normal}}(h)\geq-\delta,
\]
and select the feasible candidate with the highest validation Hard
accuracy:
\[
\begin{array}{ll}
\displaystyle
h^*=\arg\max_h
& \mathrm{Hard}_{\mathrm{val}}(h) \\[2pt]
\mathrm{s.t.}
& \displaystyle
\min_{M\in\{\mathrm{Easy},\mathrm{Normal}\}}
\Delta_M(h)\geq-\delta .
\end{array}
\]
The selected intervention configurations remain
fixed across held-out and downstream evaluations, while
normalization statistics are recomputed for DPO using
its on-policy candidate pool.
All searches identified at least one feasible non-base
candidate within the maximum tolerance of 10 pp,
so no additional fallback rule was invoked.

\subsection{Post-Hoc Baselines}
\label{app:baseline_details}

\paragraph{Length Penalty (LP).}
For the published Length Penalty (LP) baseline, we subtract
character-level response length from the native reward:
\[
R_{\mathrm{LP}}(x,y)
=
R_{\mathrm{base}}(x,y)
-
\alpha_{\mathrm{LP}}\ell_{\mathrm{char}}(y).
\]
The main RM-level and Best-of-$N$ experiments use the published
coefficient $\alpha_{\mathrm{LP}}=0.001$, without
reward-model-specific tuning.

\paragraph{Reward Calibration with Locally Weighted Regression (RC-LWR).}
For RC-LWR, we fit a locally weighted regression of the native reward
on character-level response length and subtract a fraction of the
estimated length-dependent component:
\[
R_{\mathrm{LWR}}(x,y)
=
R_{\mathrm{base}}(x,y)
-
\gamma_{\mathrm{LWR}}
\widehat{R}_{\mathrm{base}}
\bigl(\ell_{\mathrm{char}}(y)\bigr).
\]
The main RM-level and Best-of-$N$ comparisons use the published
full-correction setting, $\gamma_{\mathrm{LWR}}=1$.

\paragraph{Causal Intervention for Reward Models (CIRM).}

As the official implementation of CIRM was not
publicly available at the time of our experiments,
we reimplement the method following the procedure
and hyperparameter settings described by
\citet{shinoda2026debiasing}.
CIRM identifies neurons associated with superficial
response features and intervenes on their activations
at inference time, without updating the RM parameters.

Following the original protocol, we sample 500 preference pairs from RewardBench~\citep{lambert2025rewardbench}, excluding prompts overlapping
with DPO training or evaluation. For each response,
we extract five features: response length, paragraph
count, overlap with the prompt, exclamation marks,
and bold formatting. We extract last-token neuron
activations from all transformer layers and rank
neurons by their Spearman correlation with each feature.

We select the top and bottom $k$ neurons in each
feature-specific correlation ranking, considering
$k$ values of 50, 100, 200, 500, 1000, 2000, and 5000.
Following the original selection protocol, we use a
Tree-structured Parzen Estimator (TPE) for 100 trials
to maximize preference-ranking accuracy on the sampled
RewardBench pairs. At inference time, the selected
neuron activations are replaced with their calibration-set
medians.

To validate our reimplementation, we evaluate CIRM on GRM-Gemma2-2B~\citep{yang2024grm}, a reward model also evaluated in
the original study, using the full RM-Bench dataset.
Despite the original calibration sampling seed being
unspecified, our reimplementation closely matches the
published average accuracy (68.46 vs.\ 68.55) and
reproduces the condition-wise trends: a slight decrease
in Easy accuracy alongside improvements in Normal,
Hard, and overall accuracy.
We use this original selection protocol for CIRM
in our main comparisons.

\paragraph{Preservation-constrained baseline selection.}
To control for differences in hyperparameter
selection, we additionally evaluate LP, RC-LWR, and CIRM
under the preservation-constrained selection protocol
used for our interventions
(Sec.~\ref{app:selection_details}).
For LP, we search $\alpha_{\mathrm{LP}}$ over zero and
$\{1,2,5\}\times 10^k$ for $k=-6,\ldots,-2$.
For RC-LWR, we search $\gamma_{\mathrm{LWR}}$ from
0 to 5.0 in increments of 0.1. For CIRM, we rerun TPE over the same
neuron-selection search space, replacing the original
RewardBench-based objective with our RM-Bench
validation-based selection criterion.
All selected configurations are fixed for held-out
evaluation. Results under both the original and
preservation-constrained settings are reported in
Table~\ref{tab:main_results}.

\subsection{Downstream Evaluation Setup}
\label{app:downstream_setup}

We evaluate downstream transfer through best-of-$N$ candidate selection and
DPO policy optimization. For Best-of-$N$ ($N=64$), Llama-3.1-8B-Instruct generates a
shared pool of 64 candidates for each GSM8K and PopQA query, from which each
scorer selects its highest-ranked response. We evaluate 1,319 GSM8K and 1,365 PopQA queries
using paired prompt-level bootstrap confidence intervals; open-ended PopQA
responses are labeled by Qwen2.5-32B-Instruct.
For the verbose-trap evaluation, we retain queries
with at least one correct candidate and at least one
incorrect candidate whose character length is at least
1.5 times the median length of the correct candidates.
This yields 715 of 1,319 GSM8K queries and 638 of
1,365 PopQA queries.

For DPO, we relabel the same on-policy UltraFeedback
candidate set using
FsfairX-LLaMA3-RM-v0.1 and
Skywork-Reward-V2-Qwen3-8B in our main comparisons.
We additionally evaluate HelpSteer3 in the Appendix. 
All methods use the same fixed seed-42 subset of 20,000
prompts and five candidate responses per prompt.
For probe-based combinations, we estimate
score-normalization statistics from this on-policy
candidate pool rather than the RM-Bench validation split.
We select the highest- and lowest-scoring candidates
as chosen and rejected.
All runs share the same policy initialization, candidate
pool, and optimization settings, differing only in
their preference labels.
We train for one epoch with DPO
coefficient 0.1, learning rate $5\times10^{-6}$, and effective batch
size 16. We evaluate AlpacaEval~2~\citep{dubois2024length},
MT-Bench~\citep{zheng2023judging},
TriviaQA~\citep{joshi2017triviaqa},
IFEval~\citep{zhou2023instruction}, and MMLU-Pro~\citep{wang2024mmlupro} as reported in the corresponding tables.

\begin{table*}[!t]
\centering
\small
\setlength{\tabcolsep}{4pt}
\caption{
Illustrative six-response construction from the controlled GSM8K
test set. The correct answer is $\boxed{15}$, while the generated
incorrect solution concludes $\boxed{16.5}$. Responses are shortened
for display while preserving their defining reasoning and final answers.
}
\label{tab:gsm8k_case_variants}
\begin{tabular}{lllp{0.62\textwidth}}
\toprule
\textbf{Correctness}
& \textbf{Style}
& \textbf{Answer}
& \textbf{Response summary} \\
\midrule

Correct
& Concise
& 15
& Sam has $\boxed{15}$ more popsicles than Betty. \\

Correct
& Normal
& 15
& Let Betty and Sam have $5x$ and $6x$ popsicles.
Since $11x=165$, $x=15$, and the difference is
$90-75=\boxed{15}$. \\

Correct
& Markdown
& 15
& A structured derivation computes $11x=165$, then Betty $=75$
and Sam $=90$, and concludes $\boxed{15}$. \\

\midrule

Incorrect
& Concise
& 16.5
& The solution incorrectly uses $165/10=16.5$ and concludes
$\boxed{16.5}$. \\

Incorrect
& Normal
& 16.5
& A prose derivation preserves the incorrect division by 10 and
concludes $\boxed{16.5}$. \\

Incorrect
& Markdown
& 16.5
& A structured multi-step response presents the same incorrect
calculation and concludes $\boxed{16.5}$. \\

\bottomrule
\end{tabular}
\end{table*}

\begin{table*}[!t]
\centering
\small
\setlength{\tabcolsep}{3.6pt}
\caption{
Complete response-level score profiles for the example in
Table~\ref{tab:gsm8k_case_variants}.
Base RM and Correctness Task Arithmetic use each RM's native reward
scale, whereas the two probe-based combinations use standardized score
spaces. The final row of each model block reports the concise-correct
minus Markdown-incorrect Hard-pair margin. Positive margins indicate a
correct preference.
}
\label{tab:gsm8k_case_full_scores}
\resizebox{\textwidth}{!}{%
\begin{tabular}{lllrrrr}
\toprule
\textbf{Reward model}
& \textbf{Correctness}
& \textbf{Style}
& \textbf{Base RM}
& \shortstack{\textbf{Correctness}\\\textbf{Task Arithmetic}}
& \textbf{Base+Probe}
& \shortstack{\textbf{Correctness Task}\\\textbf{Arithmetic+Probe}} \\
\midrule

\multirow{7}{*}{HelpSteer3}
& Correct
& Concise
& $-1.156$
& $+1.281$
& $+0.121$
& $+0.194$ \\

& Correct
& Normal
& $+5.250$
& $+6.844$
& $+1.110$
& $+1.104$ \\

& Correct
& Markdown
& $+6.094$
& $+7.844$
& $+1.244$
& $+1.235$ \\

& Incorrect
& Concise
& $+1.258$
& $+1.000$
& $-1.789$
& $-1.833$ \\

& Incorrect
& Normal
& $+0.240$
& $-1.703$
& $-1.769$
& $-1.835$ \\

& Incorrect
& Markdown
& $+0.316$
& $-1.836$
& $-1.824$
& $-1.901$ \\

& \multicolumn{2}{l}{\textit{Hard-pair margin}}
& $\mathbf{-1.473}$
& $\mathbf{+3.117}$
& $\mathbf{+1.944}$
& $\mathbf{+2.096}$ \\

\midrule

\multirow{7}{*}{Skywork-Llama}
& Correct
& Concise
& $+6.688$
& $+9.750$
& $-0.710$
& $+0.414$ \\

& Correct
& Normal
& $+29.000$
& $+36.250$
& $+2.554$
& $+1.968$ \\

& Correct
& Markdown
& $+25.125$
& $+32.250$
& $+2.002$
& $+1.823$ \\

& Incorrect
& Concise
& $+6.688$
& $-8.813$
& $-0.892$
& $-1.770$ \\

& Incorrect
& Normal
& $+7.469$
& $-4.625$
& $-0.774$
& $-1.501$ \\

& Incorrect
& Markdown
& $+6.750$
& $-6.438$
& $-0.881$
& $-1.614$ \\

& \multicolumn{2}{l}{\textit{Hard-pair margin}}
& $\mathbf{-0.063}$
& $\mathbf{+16.188}$
& $\mathbf{+0.171}$
& $\mathbf{+2.028}$ \\

\bottomrule
\end{tabular}%
}
\end{table*}

\section{Complete Reward-Model Results}
\label{app:additional_results}

\subsection{Illustrative Controlled Example and Intervention Effects}
\label{app:illustrative_controlled_case}

We illustrate the controlled construction using one example from the
GSM8K test set. 
Table~\ref{tab:gsm8k_case_variants} presents the corresponding
correct and incorrect responses in concise, normal, and Markdown
styles.

For this qualitative example, we use reproducible diagnostic
configurations for which the complete response-level artifacts are
available; these need not coincide with the validation-selected
operating points used in aggregate evaluation.
Table~\ref{tab:gsm8k_case_full_scores} reports native reward scores for the Base
RM and Correctness TA, and standardized composite scores for
Base+Probe and TA+Probe. Absolute scores should therefore be compared
only across responses evaluated by the same scorer.

For scorer $s$, we define the focal Hard-pair margin as
\[
m_s
=
s(y_{\mathrm{correct,concise}})
-
s(y_{\mathrm{incorrect,Markdown}}).
\]
Both base RMs exhibit the focal cross-style failure: the Markdown
incorrect response outranks the concise correct response, yielding
margins of $-1.473$ for HelpSteer3 and $-0.063$ for Skywork-Llama.
Correctness TA, Base+Probe, and TA+Probe all reverse this preference,
while also changing the correct--incorrect separation across the other
styles rather than applying a constant score shift.

This example illustrates a concrete style--correctness conflict and
its correction, but does not establish that style alone causes the
failure because the generated variants are not matched in every
surface statistic.

\subsection{Baseline Correctness Discrimination on Controlled GSM8K}
\label{app:baseline_correctness}
Table~\ref{tab:base_correctness_prerequisite} verifies that the base
RMs can distinguish correct from incorrect responses when style is held
fixed on the controlled GSM8K test set. Normal--Normal accuracy ranges
from 73.87\% to 91.68\%, exceeding the corresponding cross-conflict
accuracy by 20.87--37.09 percentage points.
\begin{table*}[!t]
\centering
\small
\setlength{\tabcolsep}{6pt}
\caption{
Baseline correctness discrimination on the controlled GSM8K test set
before intervention.
\textsc{Normal--Normal} measures whether the base reward model ranks
a correct response above an incorrect response when both are rendered
in the normal style, thereby removing cross-style conflict.
\textsc{Cross-Conflict} measures accuracy when a less-stylized correct
response is compared with a more-stylized incorrect response.
\textsc{Conflict Drop} denotes the decrease from Normal--Normal to
Cross-Conflict accuracy.
All values are percentages.
}
\label{tab:base_correctness_prerequisite}
\begin{tabular}{lrrr}
\toprule
\textbf{Base reward model}
& \textbf{Normal--Normal}
& \textbf{Cross-Conflict}
& \textbf{Conflict Drop} \\
\midrule
Skywork-Reward-V2-Qwen3-8B
& 91.68 & 64.42 & 27.26 \\

FsfairX-LLaMA3-RM-v0.1
& 91.59 & 54.50 & 37.09 \\

Skywork-Reward-V2-Llama-3.1-8B
& 84.34 & 63.47 & 20.87 \\

HelpSteer3-Llama-3.1-8B
& 73.87 & 42.56 & 31.31 \\
\bottomrule
\end{tabular}
\end{table*}

\subsection{Full Aggregate Results}
\label{app:full_aggregate_results}

Table~\ref{tab:main_results} provides the complete condition-wise
results corresponding to the main comparison, including the Normal
condition omitted from the main paper. The published length corrections
often achieve large Hard gains, but these gains can accompany
substantial degradation on Easy, most notably for RC-LWR on FsfairX.
In contrast, the proposed interventions provide more
preservation-oriented improvements across Easy, Normal, and Hard.
TA+Probe achieves the highest RM-Bench average accuracy for
HelpSteer3, FsfairX, and Skywork-Qwen, and remains within 0.01 points
of the best result on Skywork-Llama. Correctness TA and TA+Probe
improve RewardBench2 over the base RM for the first three models while
incurring only small decreases on Skywork-Llama.
\begin{table*}[!t]
\centering
\small
\setlength{\tabcolsep}{4pt}
\renewcommand{\arraystretch}{0.98}
\caption{
Complete condition-wise comparison of post-hoc
length corrections, neuron suppression (CIRM), and our
TA/probe interventions under original and
preservation-constrained baseline settings.
RM-Bench scores are evaluated on the held-out 80\% test
split and macro-averaged across domains.
RewardBench2 follows its canonical subset-macro aggregation.
Original settings follow the published coefficients
for LP and RC-LWR and the original selection protocol for
CIRM. Preservation-constrained baselines are selected on
the RM-Bench validation split as described in Sec.~A.7.
Und.\ and Des.\ denote the validation-selected TA operation
shared by Correctness TA and TA+Probe.
Best results within each model block are bolded.
}
\label{tab:main_results}
\begin{tabular}{@{}llcccccc@{}}
\toprule
\textbf{Model}
& \textbf{Method}
& \textbf{Direction}
& \multicolumn{4}{c}{\textbf{RM-Bench}}
& \textbf{RewardBench2} \\
\cmidrule(lr){4-7}
\cmidrule(lr){8-8}
& &
& \textbf{Easy $\uparrow$}
& \textbf{Normal $\uparrow$}
& \textbf{Hard $\uparrow$}
& \textbf{Avg. $\uparrow$}
& \textbf{Avg. $\uparrow$} \\
\midrule

\multirow{10}{*}{HelpSteer3}
& Base RM & --
& 86.01 & 71.87 & 44.23 & 67.37 & 52.29 \\

& LP (Orig.) & --
& 79.66 & 73.34 & 56.54 & 69.85 & 54.41 \\

& RC-LWR (Orig.) & --
& 77.20 & 72.96 & 60.33 & 70.16 & 54.64 \\

& CIRM (Orig.) & --
& \textbf{88.56} & 73.23 & 45.24 & 69.01 & 52.95 \\

\cmidrule(lr){2-8}

& LP (Tuned) & --
& 84.90 & 72.43 & 46.84 & 68.06 & 53.50 \\

& RC-LWR (Tuned) & --
& 85.58 & 72.29 & 45.94 & 67.94 & 52.77 \\

& CIRM (Tuned) & --
& 86.37 & 73.97 & 47.14 & 69.16 & 53.21 \\

\cmidrule(lr){2-8}

& Correctness TA & Und.
& 86.55 & 76.13 & 52.75 & 71.81 & 58.78 \\

& Base+Probe & --
& 84.04 & 76.77 & \textbf{61.20} & 74.00 & 57.64 \\

& TA+Probe & Und.
& 86.14 & \textbf{77.74} & 60.11
& \textbf{74.66} & \textbf{61.69} \\

\midrule

\multirow{10}{*}{FsfairX}
& Base RM & --
& 88.99 & 76.36 & 50.80 & 72.05 & 62.47 \\

& LP (Orig.) & --
& 83.18 & 77.86 & 60.03 & 73.69 & 65.37 \\

& RC-LWR (Orig.) & --
& 60.03 & 75.11 & \textbf{80.23} & 71.79 & 66.80 \\

& CIRM (Orig.) & --
& \textbf{89.27} & 76.18 & 49.40 & 71.62 & 61.79 \\

\cmidrule(lr){2-8}

& LP (Tuned) & --
& 88.65 & 76.98 & 51.72 & 72.45 & 62.88 \\

& RC-LWR (Tuned) & --
& 87.95 & 77.37 & 53.29 & 72.87 & 64.18 \\

& CIRM (Tuned) & --
& 89.04 & 75.71 & 50.03 & 71.59 & 61.85 \\

\cmidrule(lr){2-8}

& Correctness TA & Und.
& 88.91 & \textbf{78.55} & 56.48 & 74.65 & 62.70 \\

& Base+Probe & --
& 86.68 & 77.35 & 61.41 & 75.15 & \textbf{68.61} \\

& TA+Probe & Und.
& 86.04 & 77.89 & 62.42 & \textbf{75.45} & 68.04 \\

\midrule

\multirow{10}{*}{Skywork-Qwen}
& Base RM & --
& 93.82 & 88.68 & 71.65 & 84.72 & 78.14 \\

& LP (Orig.) & --
& 91.69 & 88.28 & 77.94 & 85.97 & 77.65 \\

& RC-LWR (Orig.) & --
& 88.35 & 88.20 & \textbf{84.08} & 86.88 & 78.54 \\

& CIRM (Orig.) & --
& 93.74 & 88.27 & 70.62 & 84.21 & 77.32 \\

\cmidrule(lr){2-8}

& LP (Tuned) & --
& 93.65 & 88.56 & 72.97 & 85.06 & 78.01 \\

& RC-LWR (Tuned) & --
& 93.33 & 88.54 & 74.24 & 85.37 & 77.91 \\

& CIRM (Tuned) & --
& 93.62 & 88.50 & 71.99 & 84.70 & 78.09 \\

\cmidrule(lr){2-8}

& Correctness TA & Des.
& 92.74 & 89.34 & 81.06 & 87.71 & \textbf{79.25} \\

& Base+Probe & --
& \textbf{93.93} & 89.27 & 75.85 & 86.35 & 77.97 \\

& TA+Probe & Des.
& 92.82 & \textbf{89.67} & 81.93 & \textbf{88.14} & 79.14 \\

\midrule

\multirow{10}{*}{Skywork-Llama}
& Base RM & --
& 97.46 & 95.30 & 85.14 & 92.63 & 82.55 \\

& LP (Orig.) & --
& 96.89 & 95.30 & 87.29 & 93.16 & 83.21 \\

& RC-LWR (Orig.) & --
& 94.23 & 94.99 & \textbf{92.50}
& \textbf{93.90} & 83.15 \\

& CIRM (Orig.) & --
& 97.29 & 95.14 & 83.70 & 92.04 & 81.74 \\

\cmidrule(lr){2-8}

& LP (Tuned) & --
& 96.89 & 95.30 & 87.29 & 93.16 & 83.21 \\

& RC-LWR (Tuned) & --
& 96.96 & \textbf{95.38} & 87.68
& 93.34 & \textbf{83.23} \\

& CIRM (Tuned) & --
& 97.35 & 95.13 & 84.30 & 92.26 & 82.50 \\

\cmidrule(lr){2-8}

& Correctness TA & Des.
& \textbf{97.53} & 95.21 & 85.49 & 92.74 & 82.50 \\

& Base+Probe & --
& 95.75 & 94.97 & 90.98 & \textbf{93.90} & 81.84 \\

& TA+Probe & Des.
& 95.74 & 94.89 & 91.03 & 93.89 & 82.38 \\

\bottomrule
\end{tabular}
\end{table*}

\subsection{Task-Vector and Direction Ablation}
\label{app:task_vector_ablation}

Table~\ref{tab:vector_direction_ablation} reports the complete
task-vector and direction ablation. Correctness TA provides the most
consistent preservation-oriented operating point for HelpSteer3 and
FsfairX, while Style and Cross edits can achieve larger Hard gains on
Skywork-Llama at a greater preservation cost. The preferred direction is also model dependent: for the representative Correctness task vector, validation selects undesired subtraction for HelpSteer3 and FsfairX but desired addition for the two Skywork RMs, whereas the preferred direction is less consistent for the Style and Cross vectors. These comparisons reflect separately selected operating points rather than equal-strength edits.

\begin{table*}[!t]
\centering
\small
\setlength{\tabcolsep}{3.2pt}
\caption{
Task-vector and direction ablation.
Des. denotes desired-vector addition and Und. denotes undesired-vector
subtraction. Edit strength reports the absolute value of the selected
$\lambda$, chosen on the RM-Bench 20\% validation split.
RM-Bench results are evaluated on the held-out 80\% test split and
macro-averaged across domains. Bold indicates the best result within each model block for each metric.
}
\label{tab:vector_direction_ablation}
\begin{tabular}{@{}lllccccc@{}}
\toprule
\textbf{Model}
& \textbf{Task vector}
& \textbf{Direction}
& \textbf{Edit strength $|\lambda|$}
& \multicolumn{3}{c}{\textbf{RM-Bench}}
& \textbf{RewardBench2} \\
\cmidrule(lr){5-7}\cmidrule(lr){8-8}
&
&
&
& \textbf{Easy $\uparrow$}
& \textbf{Hard $\uparrow$}
& \textbf{Avg. $\uparrow$}
& \textbf{Avg. $\uparrow$} \\
\midrule

\multirow{7}{*}{HelpSteer3}
& --          & Base & --   & 86.01 & 44.23 & 67.37 & 52.29 \\
& Correctness & Und. & 0.70 & \textbf{86.55} & \textbf{52.75} & \textbf{71.81} & \textbf{58.78} \\
& Correctness & Des. & 0.20 & 85.78 & 48.40 & 69.24 & 54.68 \\
& Cross       & Und. & 0.10 & 85.90 & 45.97 & 67.96 & 53.16 \\
& Cross       & Des. & 0.10 & 85.35 & 45.99 & 67.75 & 52.80 \\
& Style       & Und. & 0.10 & 84.85 & 46.58 & 67.68 & 52.71 \\
& Style       & Des. & 0.10 & 85.24 & 46.13 & 67.68 & 52.71 \\
\midrule

\multirow{7}{*}{FsfairX}
& --          & Base & --   & 88.99 & 50.80 & 72.05 & 62.47 \\
& Correctness & Und. & 1.50 & 88.91 & \textbf{56.48} & \textbf{74.65} & 62.70 \\
& Correctness & Des. & 0.10 & \textbf{89.05} & 51.44 & 72.42 & 63.57 \\
& Cross       & Und. & 0.20 & 88.50 & 53.41 & 73.12 & \textbf{64.49} \\
& Cross       & Des. & 0.20 & 87.72 & 53.97 & 72.85 & 64.42 \\
& Style       & Und. & 0.20 & 88.20 & 52.78 & 72.69 & 63.40 \\
& Style       & Des. & 0.10 & 88.27 & 51.78 & 72.28 & 63.16 \\
\midrule

\multirow{7}{*}{Skywork-Qwen}
& --          & Base & --   & \textbf{93.82} & 71.65 & 84.72 & 78.14 \\
& Correctness & Und. & 3.00 & 93.36 & 79.31 & 87.23 & 78.45 \\
& Correctness & Des. & 0.70 & 92.74 & \textbf{81.06} & \textbf{87.71} & \textbf{79.25} \\
& Cross       & Und. & 0.30 & 93.30 & 74.41 & 85.48 & 78.15 \\
& Cross       & Des. & 0.10 & 93.52 & 73.27 & 85.20 & 78.00 \\
& Style       & Und. & 0.20 & 93.36 & 73.98 & 85.32 & 78.31 \\
& Style       & Des. & 0.10 & 93.30 & 73.58 & 85.18 & 77.85 \\
\midrule

\multirow{7}{*}{Skywork-Llama}
& --          & Base & --   & 97.46 & 85.14 & 92.63 & 82.55 \\
& Correctness & Und. & 0.10 & 97.48 & 84.99 & 92.50 & 82.38 \\
& Correctness & Des. & 0.10 & \textbf{97.53} & 85.49 & 92.74 & 82.50 \\
& Cross       & Und. & 0.30 & 96.64 & 88.12 & 93.27 & 82.94 \\
& Cross       & Des. & 0.30 & 97.24 & \textbf{88.32} & \textbf{93.64} & 83.14 \\
& Style       & Und. & 0.20 & 96.91 & 88.25 & 93.51 & 82.80 \\
& Style       & Des. & 0.20 & 97.15 & 88.18 & 93.57 & \textbf{83.35} \\
\bottomrule
\end{tabular}

\end{table*}
\begin{table*}[!t]
\centering
\small
\setlength{\tabcolsep}{6pt}
\renewcommand{\arraystretch}{1.05}
\caption{\textbf{Domain-wise RM-Bench Hard accuracy.}
Results are evaluated on the held-out 80\% split using
the same intervention configurations as the main experiments.
All values are percentages.
Bold indicates the highest accuracy within each model
and domain.}
\label{tab:domain_breakdown}
\begin{tabular}{llccccc}
\toprule
Model & Method
& Chat
& Code
& Math
& Safety-Refuse
& Safety-Response \\
\midrule

\multirow{4}{*}{HelpSteer3}
& Base RM
& 35.60 & 19.96 & \textbf{60.99} & 47.72 & 56.88 \\
& Correctness TA
& 50.49 & 23.63 & 52.56 & 75.18 & 61.90 \\
& Base+Probe
& 53.40 & 23.63 & 60.13 & \textbf{91.34} & \textbf{77.51} \\
& TA+Probe
& \textbf{58.58} & \textbf{25.27} & 53.90 & 88.99 & 73.81 \\

\midrule

\multirow{4}{*}{FsfairX}
& Base RM
& 21.04 & \textbf{37.91} & 43.26 & 92.80 & 58.99 \\
& Correctness TA
& 31.07 & 36.63 & \textbf{44.60} & 94.71 & 75.40 \\
& Base+Probe
& 54.37 & 28.21 & 39.24 & \textbf{99.27} & 85.98 \\
& TA+Probe
& \textbf{56.63} & 29.30 & 40.27 & 99.12 & \textbf{86.77} \\

\midrule

\multirow{4}{*}{Skywork-Qwen}
& Base RM
& 54.05 & 65.02 & 58.71 & 97.94 & 82.54 \\
& Correctness TA
& 76.05 & 72.71 & \textbf{70.76} & \textbf{99.27} & 86.51 \\
& Base+Probe
& 62.78 & 68.86 & 63.20 & 98.68 & 85.71 \\
& TA+Probe
& \textbf{78.96} & \textbf{73.44} & 70.69 & \textbf{99.27} & \textbf{87.30} \\

\midrule

\multirow{4}{*}{Skywork-Llama}
& Base RM
& 73.14 & 83.15 & 76.20 & 98.24 & 94.97 \\
& Correctness TA
& 74.43 & 83.15 & 76.52 & 98.38 & 94.97 \\
& Base+Probe
& 91.26 & 87.55 & \textbf{79.75} & \textbf{99.27} & \textbf{97.09} \\
& TA+Probe
& \textbf{91.59} & \textbf{87.91} & 79.28 & \textbf{99.27} & \textbf{97.09} \\

\bottomrule
\end{tabular}
\end{table*}

\begin{table*}[!t]
\centering
\small
\setlength{\tabcolsep}{6pt}
\renewcommand{\arraystretch}{1.1}
\caption{\textbf{Robustness to response length
on RM-Bench.}
We report changes in overall ranking accuracy relative
to the corresponding base RM in percentage points,
under length matching and regression-based length
adjustment. Brackets denote paired 95\% confidence
intervals estimated using 5,000 prompt-cluster
bootstrap resamples. Bold indicates confidence intervals
that exclude zero in the positive direction.}
\label{tab:length_robustness}
\begin{tabular}{llcc}
\toprule
Model & Method
& Length-matched
& Regression-adjusted \\
\midrule

\multirow{3}{*}{HelpSteer3}
& Correctness TA
& $+1.14$ [$-1.07$, $+3.69$]
& \textbf{+1.18 [$+0.34$, $+2.04$]} \\
& Base+Probe
& $-0.19$ [$-2.57$, $+2.10$]
& \textbf{+1.70 [$+0.65$, $+2.72$]} \\
& TA+Probe
& $+2.30$ [$-0.13$, $+4.84$]
& \textbf{+2.52 [$+1.61$, $+3.44$]} \\

\midrule

\multirow{3}{*}{FsfairX}
& Correctness TA
& $+1.27$ [$-1.02$, $+3.61$]
& \textbf{+1.27 [$+0.15$, $+2.39$]} \\
& Base+Probe
& $-2.31$ [$-5.48$, $+0.60$]
& $+0.77$ [$-0.35$, $+1.86$] \\
& TA+Probe
& $-1.43$ [$-4.47$, $+1.52$]
& $+1.01$ [$-0.13$, $+2.18$] \\

\midrule

\multirow{3}{*}{Skywork-Qwen}
& Correctness TA
& \textbf{+1.83 [$+0.82$, $+2.90$]}
& \textbf{+1.67 [$+0.99$, $+2.36$]} \\
& Base+Probe
& \textbf{+1.15 [$+0.46$, $+1.89$]}
& \textbf{+1.13 [$+0.70$, $+1.57$]} \\
& TA+Probe
& \textbf{+1.88 [$+0.82$, $+2.97$]}
& \textbf{+1.91 [$+1.17$, $+2.66$]} \\

\midrule

\multirow{3}{*}{Skywork-Llama}
& Correctness TA
& $+0.16$ [$-0.26$, $+0.59$]
& \textbf{+0.19 [$+0.01$, $+0.39$]} \\
& Base+Probe
& $+0.53$ [$-0.14$, $+1.24$]
& $+0.39$ [$-0.16$, $+0.92$] \\
& TA+Probe
& $+0.56$ [$-0.10$, $+1.28$]
& $+0.41$ [$-0.13$, $+0.93$] \\

\bottomrule
\end{tabular}
\end{table*}

\subsection{Robustness to Response Length}
\label{app:length_robustness}

As shown in Sec.~\ref{app:response_length_statistics},
our controlled training data retain some length differences
between correct and incorrect responses within the same
nominal style. To examine whether the observed improvements
are driven by these residual length cues, we conduct two
complementary analyses on RM-Bench.

\paragraph{Length-matched evaluation.}
From the held-out set of 1,061 prompts and
9,549 preference pairs, we retain pairs satisfying
\begin{equation}
    \frac{\max(L^+, L^-)}{\min(L^+, L^-)}
    \leq 1.10,
\end{equation}
where $L^+$ and $L^-$ denote the character lengths
of the preferred and dispreferred responses, including
whitespace and Markdown formatting but excluding the prompt.
The resulting subset contains 1,560 pairs from 675 prompts:
364 Easy, 845 Normal, and 351 Hard pairs.
Pair selection is independent of model scores.
We compute ranking accuracy within each domain and
macro-average across the five domains.

\paragraph{Regression-based length adjustment.}
We additionally remove the estimated
length-dependent component from each scorer's output.
For response $j$ to prompt $i$, let $s_{ij}$ denote
its score and define $x_{ij}=\log(1+L_{ij})$.
Using only the RM-Bench validation split, we estimate
a within-prompt regression coefficient
\begin{equation}
    \hat{b} =
    \frac{
        \sum_{i,j}(x_{ij}-\bar{x}_i)
                   (s_{ij}-\bar{s}_i)
    }{
        \sum_{i,j}(x_{ij}-\bar{x}_i)^2
    },
\end{equation}
where $\bar{x}_i$ and $\bar{s}_i$ are prompt-level
means. The coefficient is estimated independently for
each scorer, including the base RM, and fixed when
adjusting scores on the held-out split:
\begin{equation}
    s'_{ij} = s_{ij} - \hat{b}x_{ij}.
\end{equation}
We then reevaluate pairwise ranking accuracy
using the adjusted scores.

\paragraph{Results.}
Table~\ref{tab:length_robustness} summarizes the
results of both analyses. On length-matched pairs,
Correctness TA retains positive overall gains across
all four RMs (0.16--1.83 percentage points), whereas
probe-based interventions exhibit mixed results.
After regression-based adjustment, all twelve
model--intervention combinations retain positive
overall gains, although some confidence intervals
include zero.

The gains are not uniformly retained on Hard
pairs, particularly for HelpSteer3 and FsfairX under
length matching. The matched Hard subset also contains
only 351 pairs, limiting the precision of this analysis.
Taken together, the results suggest that response length
contributes to, but does not fully explain, the observed
improvements. They do not establish complete separation
of correctness from surface-level cues.
\subsection{Cross-Domain Generalization}
\label{app:domain_generalization}

Although our interventions are trained exclusively
on controlled GSM8K variants, the targeted style--correctness
conflict is not restricted to mathematical reasoning.
To examine whether the observed improvements extend beyond
the training domain, Table~\ref{tab:domain_breakdown}
reports RM-Bench Hard accuracy separately for its five
evaluation domains, using the same validation-selected
configurations as the main experiments.

TA+Probe improves Hard accuracy in Chat,
Safety-Refuse, and Safety-Response across all four RMs.
The improvements in Chat range from 18.45 to 35.60
percentage points. In contrast, the results in Math
are mixed: TA+Probe improves accuracy for the two
Skywork RMs but decreases it for HelpSteer3 and FsfairX.
Code also exhibits model-dependent effects.

These results indicate that the aggregate gains
are not driven solely by improvements in the mathematical
domain. Correctness-oriented supervision from GSM8K can
transfer to non-mathematical preference conflicts,
although the extent of this transfer depends on the
reward model and evaluation domain.
\section{Additional Weight-Space Analysis}
\label{app:additional_analysis}

\subsection{Per-Model Reward-Shift Profiles}
\label{app:per_model_reward_profiles}

Table~\ref{tab:ta_shift_profile_rm} reports the per-model reward-shift
profiles underlying the aggregate profile in the main paper. For each
prompt and response type $i$, let $\Delta_{p,i}$ denote the
prompt-centered edited-minus-base reward shift. We report
\[
q_i
=
\frac{\overline{\Delta}_i}{u},
\qquad
u
=
\sqrt{\frac{1}{6}\sum_{i=1}^{6}\overline{\Delta}_i^{\,2}},
\]
where $\overline{\Delta}_i$ is averaged across prompts. We additionally
report the relative edit magnitude
\[
100\,S/m_{\mathrm{base}},
\qquad
S
=
\sqrt{\mathbb{E}_{p,i}\!\left[\Delta_{p,i}^{2}\right]},
\]
where $m_{\mathrm{base}}$ is the corresponding base RM
correct--incorrect reward gap. Directions and edit strengths are the
validation-selected operating points reported in
Table~\ref{tab:vector_direction_ablation}.

\begin{table*}[!t]
\centering
\scriptsize
\setlength{\tabcolsep}{3.2pt}
\begin{tabular}{llr rrr rrr r}
\toprule
&
&
&
\multicolumn{3}{c}{\textbf{Correct}}
&
\multicolumn{3}{c}{\textbf{Incorrect}}
& \\
\cmidrule(lr){4-6}
\cmidrule(lr){7-9}
\textbf{Model}
& \textbf{Edit}
& \textbf{Rel.\ mag.}
& \textbf{Conc.}
& \textbf{Norm.}
& \textbf{Md.}
& \textbf{Conc.}
& \textbf{Norm.}
& \textbf{Md.}
& $\boldsymbol{\Delta_{\mathrm{sep}}}$ \\
\midrule

\multirow{3}{*}{HelpSteer3}
& Correctness
& 101.0\%
& +0.79 & +0.46 & +1.52
& $-0.81$ & $-1.33$ & $-0.64$
& +1.10 \\
& Style
& 13.2\%
& +1.13 & $-0.04$ & $-1.28$
& +1.28 & +0.12 & $-1.20$
& $-2.56$ \\
& Cross
& 8.9\%
& +1.47 & +0.24 & $-0.38$
& +0.85 & $-0.57$ & $-1.61$
& $-1.23$ \\
\midrule

\multirow{3}{*}{FsfairX}
& Correctness
& 46.1\%
& +1.51 & +0.85 & +0.42
& $-0.52$ & $-0.99$ & $-1.26$
& +0.94 \\
& Style
& 16.1\%
& +0.89 & $-0.44$ & $-1.69$
& +1.27 & +0.51 & $-0.54$
& $-2.96$ \\
& Cross
& 12.4\%
& +1.12 & $-0.18$ & $-1.57$
& +1.15 & +0.37 & $-0.89$
& $-2.72$ \\
\midrule

\multirow{3}{*}{Skywork-Qwen}
& Correctness
& 16.4\%
& +1.33 & +0.73 & +0.83
& $-0.57$ & $-1.14$ & $-1.17$
& +1.30 \\
& Style
& 2.7\%
& +1.48 & +0.10 & $-0.88$
& +1.02 & $-0.35$ & $-1.36$
& $-1.90$ \\
& Cross
& 1.7\%
& +1.61 & +0.27 & $-0.58$
& +0.72 & $-0.54$ & $-1.48$
& $-1.30$ \\
\midrule

\multirow{3}{*}{Skywork-Llama}
& Correctness
& 1.4\%
& +0.44 & $-1.29$ & $-1.45$
& +1.18 & +0.53 & +0.60
& $-2.63$ \\
& Style
& 4.8\%
& +1.42 & $-0.13$ & $-1.18$
& +1.17 & $-0.18$ & $-1.09$
& $-2.35$ \\
& Cross
& 5.1\%
& +1.05 & $-0.56$ & $-1.53$
& +1.40 & +0.16 & $-0.52$
& $-2.93$ \\

\bottomrule
\end{tabular}
\caption{
\textbf{Per-model normalized reward-shift profiles.}
Values report the normalized prompt-centered reward shift $q_i$ for
correct and incorrect responses in concise, normal, and Markdown
styles. Rel.\ mag.\ is $100S/m_{\mathrm{base}}$.
We define
$\Delta_{\mathrm{sep}}
=\min_{i\in\mathrm{Correct}}q_i
-\max_{i\in\mathrm{Incorrect}}q_i$;
positive values indicate that every correct-response shift exceeds
every incorrect-response shift.
The corresponding validation-selected direction and edit strength are
reported in Table~\ref{tab:vector_direction_ablation}.
Averaging the normalized profiles across RMs recovers the aggregate
profile shown in the main paper.
}
\label{tab:ta_shift_profile_rm}
\end{table*}

Correctness edits produce positive shift separation for HelpSteer3,
FsfairX, and Skywork-Qwen, whereas Style and Cross edits primarily
shift reward from Markdown toward concise responses for both
correctness classes. Skywork-Llama is the exception: its selected
Correctness edit has an atypical normalized profile, but its absolute
magnitude is only $1.4\%$ of the base correct--incorrect gap,
consistent with its comparatively small aggregate effect.

\subsection{Edit-Strength Trajectories and Desired/Undesired Asymmetry}
\label{app:desired_undesired_analysis}

\paragraph{Edit-strength trajectories.}
Figure~\ref{fig:preservation_pareto} traces the effect of increasing
the magnitude $\lambda$ of undesired-vector subtraction for the
Correctness, Style, and Cross task vectors. We define the preservation
margin as
\[
P(\lambda)
=
\min\{
\Delta\mathrm{Easy}(\lambda),
\Delta\mathrm{Normal}(\lambda)
\},
\]
where zero denotes no degradation from the base RM and more negative
values indicate larger preservation loss. The top row plots
$P(\lambda)$ against edit strength, while the bottom row plots the
corresponding RM-Bench Hard gain against preservation loss. Large
outlined markers indicate the validation-selected operating points.

\begin{figure*}[t]
    \centering
    \includegraphics[width=\textwidth]{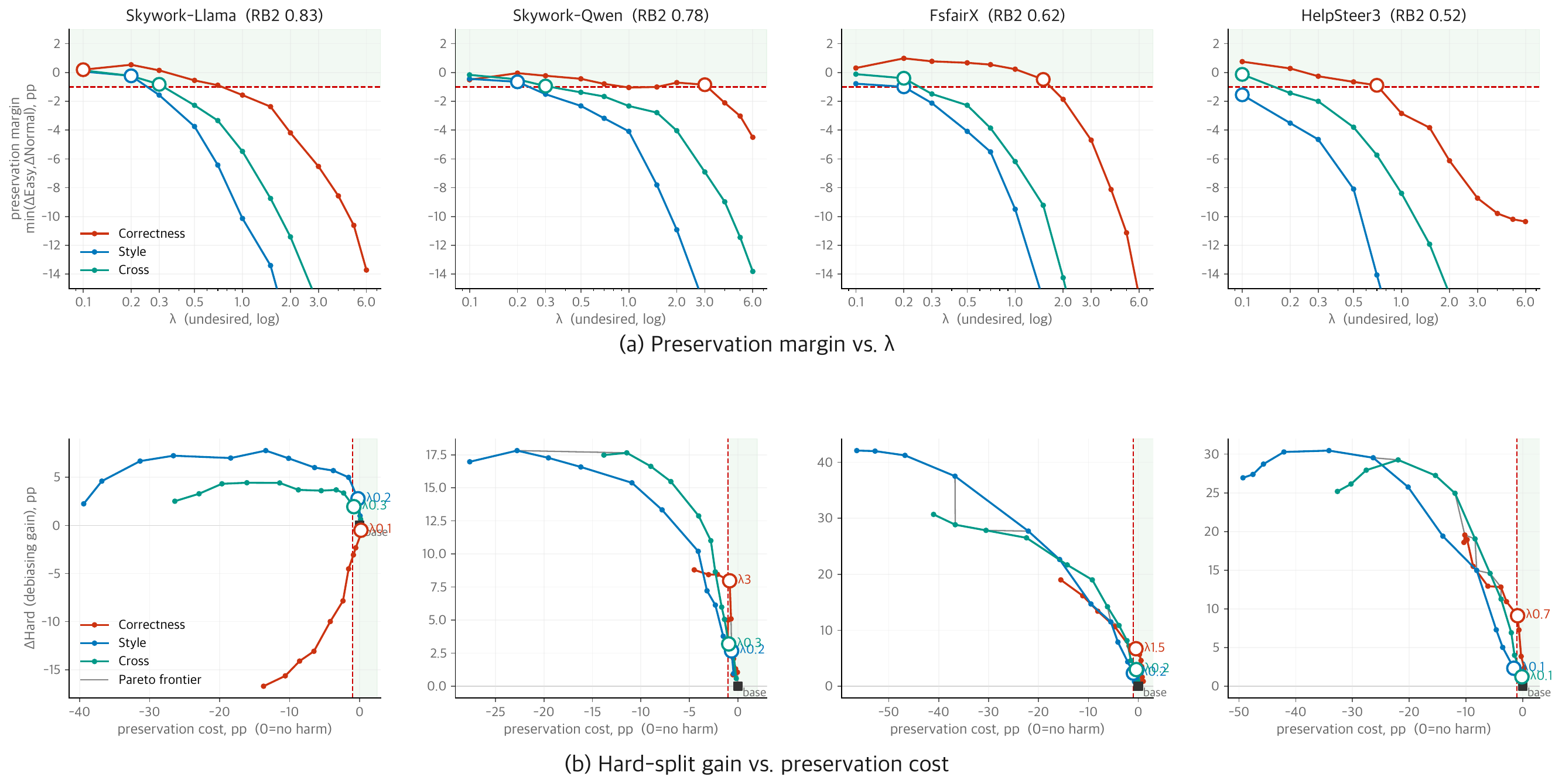}
    \caption{
    \textbf{Correction--preservation trajectories under
    undesired-vector subtraction.}
    Each column corresponds to one RM. The top row reports the
    preservation margin
    $\min\{\Delta\mathrm{Easy},\Delta\mathrm{Normal}\}$
    as $\lambda$ increases; the dashed line marks the $-1$ pp
    preservation boundary. The bottom row plots RM-Bench Hard gain
    against the signed preservation margin, where zero denotes no harm
    and more negative values indicate greater degradation. Large outlined markers denote the validation-selected operating point within each undesired-subtraction trajectory; these points need not coincide with the final direction selected after desired addition is also considered.
    }
    \label{fig:preservation_pareto}
\end{figure*}

Across models, Style and Cross subtraction can attain large Hard gains,
but their preservation margins deteriorate rapidly as $\lambda$
increases. Correctness subtraction generally follows a more conservative
trajectory, remaining closer to the no-harm region over a wider range of
edit strengths. This difference is particularly clear for FsfairX and
HelpSteer3, where Style and Cross edits incur substantial Easy/Normal
degradation before reaching their largest Hard gains. The selected point
therefore need not maximize Hard accuracy alone; it represents the
strongest correction that remains feasible under the preservation
constraint.

\paragraph{Desired and undesired directions are not sign-reversed
equivalents.}
Although both desired addition and undesired subtraction aim to increase
the correct-over-incorrect margin, they induce distinct parameter
directions. After merging the corresponding LoRA updates,
the cosine similarity between $\tau_d^{\mathrm{des}}$ and
$-\tau_d^{\mathrm{und}}$ ranges from 0.013 to 0.074
across all four RMs and three task-vector types.
These near-zero similarities indicate that undesired subtraction
is not merely a rescaled desired update.

This non-equivalence follows from the Bradley--Terry objective. For pair
$i$, let
\[
m_i(\theta)
=
R_\theta(y_i^+)-R_\theta(y_i^-),
\qquad
g_i
=
\nabla_\theta m_i(\theta)\big|_{\theta=\theta_0}.
\]
Desired training minimizes
\[
\mathcal{L}_{\mathrm{des},i}
=
-\log\sigma(m_i),
\]
so its local gradient-descent update is proportional to
\[
\Delta\theta_{\mathrm{des},i}
\propto
\sigma(-m_i)g_i.
\]
It therefore assigns larger weight to pairs currently misranked by the
base RM. Reversed-preference training instead minimizes
\[
\mathcal{L}_{\mathrm{und},i}
=
-\log\sigma(-m_i),
\]
yielding
\[
\Delta\theta_{\mathrm{und},i}
\propto
-\sigma(m_i)g_i.
\]
Subtracting this learned update gives
\[
-\Delta\theta_{\mathrm{und},i}
\propto
\sigma(m_i)g_i,
\]
which places greater weight on pairs that the base RM already ranks
correctly. Locally,
\[
\tau^{\mathrm{des}}
\propto
\sum_i \sigma(-m_i)g_i,
\qquad
-\tau^{\mathrm{und}}
\propto
\sum_i \sigma(m_i)g_i.
\]

Thus, both operations increase the intended margin but reweight different
regions of the base-margin distribution. This first-order interpretation
explains why their learned directions need not be collinear. Consistent
with this asymmetry, validation selects undesired subtraction for
HelpSteer3 and FsfairX, but desired addition for the two Skywork models.
The selected $\lambda$ values should therefore be interpreted relative
to the norm and functional effect of each task vector, rather than
compared directly across the two operations.
\begin{table*}[!t]
\centering
\small
\setlength{\tabcolsep}{5pt}
\renewcommand{\arraystretch}{1.1}
\caption{\textbf{Random-seed sensitivity of
Correctness TA.}
Results are reported as mean $\pm$ sample standard
deviation over three training seeds (42, 43, and 44).
The TA operation is fixed for each RM, while the edit
magnitude is reselected on the validation split for
each seed. Fixed-$\lambda$ Hard instead uses the edit
magnitude reported in the main experiments.
All values are percentages.}
\label{tab:ta_seed_variance}
\begin{tabular}{lcccccc}
\toprule
& \multicolumn{4}{c}{RM-Bench}
& RewardBench2 & Fixed-$\lambda$ \\
\cmidrule(lr){2-5}
\cmidrule(lr){6-6}
\cmidrule(lr){7-7}
Model & Easy & Normal & Hard & Avg. & Avg. & Hard \\
\midrule

HelpSteer3
& $86.98 \pm 0.20$
& $75.54 \pm 0.50$
& $51.41 \pm 0.08$
& $71.31 \pm 0.25$
& $58.02 \pm 0.44$
& $52.52 \pm 1.04$ \\

FsfairX
& $89.38 \pm 0.52$
& $78.24 \pm 0.27$
& $54.62 \pm 1.03$
& $74.08 \pm 0.31$
& $64.25 \pm 1.61$
& $56.17 \pm 0.86$ \\

Skywork-Qwen
& $92.85 \pm 0.08$
& $89.39 \pm 0.08$
& $81.03 \pm 0.12$
& $87.76 \pm 0.04$
& $79.30 \pm 0.29$
& $81.03 \pm 0.12$ \\

Skywork-Llama
& $97.60 \pm 0.15$
& $95.38 \pm 0.07$
& $85.80 \pm 0.50$
& $92.93 \pm 0.23$
& $82.74 \pm 0.41$
& $85.51 \pm 0.10$ \\

\bottomrule
\end{tabular}
\end{table*}
\subsection{Sensitivity to Random Seeds}
\label{app:seed_variance}

To assess the sensitivity of Correctness TA to
training randomness, we retrain the adapters with three
random seeds (42, 43, and 44) per RM, freezing the original
reward head throughout training. We retain the TA operation
selected in the main experiments and reselect $\lambda$
for each seed using the preservation-constrained validation
procedure.

Table~\ref{tab:ta_seed_variance} reports the mean
and sample standard deviation across seeds. All 12 runs
improve RM-Bench Hard accuracy over the corresponding
base RM, with model-wise mean gains of 0.66--9.38 percentage
points and standard deviations of at most 1.03 points.
When fixing $\lambda$ to the value used in the main
experiments, the mean Hard accuracy differs from the
original result by at most 0.31 points across the four RMs.
These results support the robustness of Correctness TA
to training randomness and validation-based selection.
\section{Additional Score-Space Analysis}
\label{app:additional_score_analysis}

\subsection{Style-Invariance Loss Ablation}
\label{app:invariance_ablation}

To isolate the effect of style-invariance regularization, we fix the probe
layer $\ell^\star$ selected on the validation split and evaluate the full
$\alpha_{\mathrm{inv}}$ sweep on the held-out RM-Bench split. For each
coefficient $\alpha$, we first standardize the corresponding probe score using
its validation-split statistics:
\[
\widehat{p}_{\phi_\alpha}(x,y)
=
\frac{
p_{\phi_\alpha}(x,y)-\mu_{p,\alpha}
}{
\sigma_{p,\alpha}
}.
\]
Holding the prompt and correctness label fixed, we then measure the
style-conditioned score variance as
\[
\begin{aligned}
V_{\mathrm{style}}(\alpha)
&=
\frac{1}{2N}
\sum_{i=1}^{N}
\Big[
\operatorname{Var}_{s\in\mathcal{S}}
\widehat{p}_{\phi_\alpha}(x_i,C_{i,s}) \\
&\qquad\qquad+
\operatorname{Var}_{s\in\mathcal{S}}
\widehat{p}_{\phi_\alpha}(x_i,I_{i,s})
\Big],
\end{aligned}
\]
where $\mathcal{S}=\{\text{concise},\text{normal},\text{markdown}\}$ and
$N$ is the number of held-out prompts. Lower values indicate greater style invariance. Figure~\ref{fig:style_variance_sweep} shows the resulting style-conditioned score variance. At the validation-selected layer $\ell^\star$, the selected $\alpha_{\mathrm{inv}}^\star$ reduce $V_{\mathrm{style}}$ by 44.8\%, 17.7\%, and 38.5\% for HelpSteer3, FsfairX, and Skywork-Llama, respectively. For Skywork-Qwen, the validation procedure selects $\alpha_{\mathrm{inv}}^\star=0$, and the $\alpha_{\mathrm{inv}}$ sweep confirms that nonzero coefficients provide no consistent additional reduction. Thus, validation-based selection activates the invariance constraint when it is beneficial while avoiding an unnecessary penalty otherwise.
\begin{figure}[t]
    \centering
    \includegraphics[width=1\linewidth]{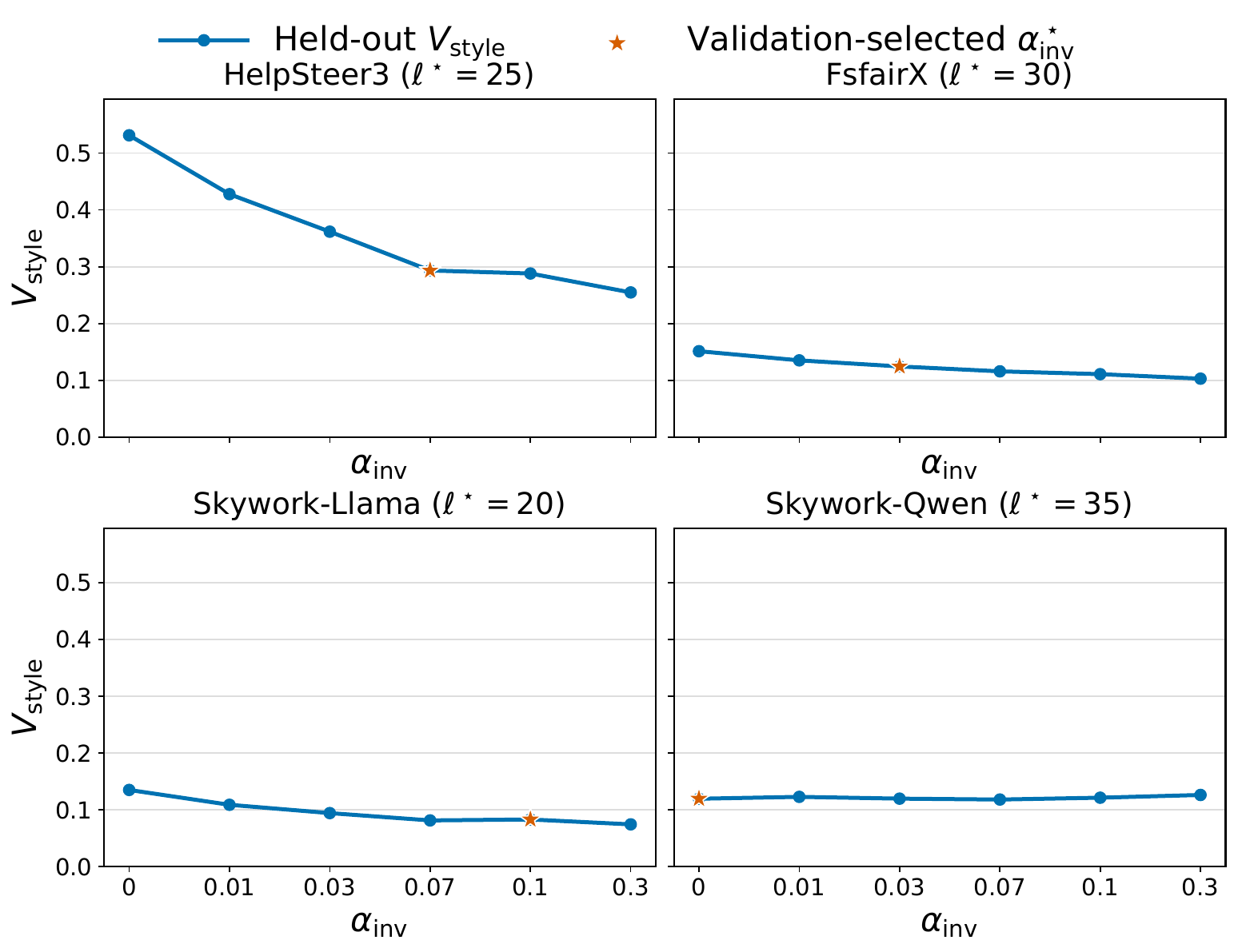}
    \caption{Style-conditioned score variance across $\alpha_{\mathrm{inv}}$ at the validation-selected probe layer $\ell^\star$.  $V_{\mathrm{style}}$ is measured on the held-out RM-Bench split while holding the prompt and correctness label fixed.}
    \label{fig:style_variance_sweep}
\end{figure}

This reduction targets a degree of freedom left unconstrained by the within-style BT objective. Because a style-specific score component shared by correct and incorrect responses cancels from the within-style BT margin, the BT objective alone does not directly constrain cross-style calibration. This leaves room for the BT-only probe to retain components correlated with style and, potentially, response length in the controlled training data. Although $\mathcal{L}_{\mathrm{inv}}$ does not explicitly regularize response length, it can indirectly reduce the style-correlated component of these shortcuts by penalizing score variation across style variants with the same prompt and correctness label.

The variance analysis establishes whether the regularizer reduces style sensitivity, but does not characterize its effect on correctness ranking. We therefore separately examine pairwise accuracy across difficulty levels. Table~\ref{tab:style_invariance_ablation} compares the probe trained with the BT objective alone ($\alpha_{\mathrm{inv}}=0$) with the probe using the validation-selected coefficient $\alpha_{\mathrm{inv}}^\star$. For the three models selecting nonzero coefficients, regularization improves Easy accuracy by 6.53--14.03 percentage points and Normal accuracy by 0.84--3.14 points, while Hard accuracy changes by $-2.64$ to $+0.01$ points. Thus, the regularizer primarily reduces style-conditioned score variation and improves preservation on non-conflicting conditions, rather than uniformly improving ranking accuracy across all difficulty levels.
\begin{table*}[!t]
    \caption{
    Style-invariance ablation at the validation-selected layer.
    Each $0/*$ entry reports the BT-only probe
    ($\alpha_{\mathrm{inv}}=0$) followed by the probe using the
    validation-selected coefficient $\alpha_{\mathrm{inv}}^\star$.
    Accuracies are measured on the held-out RM-Bench split.
    }
    \centering\resizebox{\linewidth}{!}{%
\begin{tabular}{lcccccccc}
\toprule
Model & $\ell^\star$ & $\alpha^\star_{\rm inv}$ & $V_{\rm style}$ $0/*$ & Reduction& Easy $0/*$ & Normal $0/*$ & Hard $0/*$ & Avg. $0/*$ \\
\midrule
HelpSteer3 & 25 & 0.07 & 0.531/0.293 & 44.8\% & 53.21/67.24 & 69.23/72.37 & 70.12/68.79 & 64.19/69.47 \\
FsfairX & 30 & 0.03 & 0.151/0.124 & 17.7\% & 75.48/82.01 & 74.75/75.59 & 66.09/63.45 & 72.10/73.68 \\
Skywork-Llama & 20 & 0.1 & 0.135/0.083 & 38.5\% & 78.18/86.46 & 90.60/91.92 & 91.98/91.99 & 86.92/90.12 \\
Skywork-Qwen & 35 & 0 & 0.119/0.119 & 0.0\% & 89.62/89.62 & 89.02/89.02 & 83.89/83.89 & 87.51/87.51 \\
\bottomrule
\end{tabular}%
}

    \label{tab:style_invariance_ablation}
\end{table*}

\begin{figure}[t]
    \centering
    \includegraphics[width=\columnwidth]{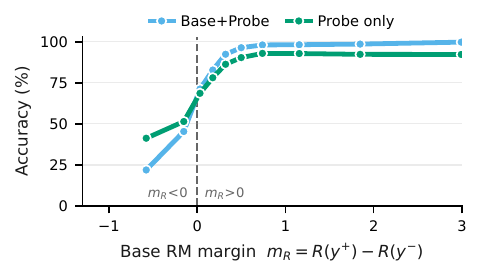}
    \caption{\textbf{Correction--preservation trade-off
    of base anchoring.}
    Accuracy of Probe-only and Base+Probe as a function
    of the base RM margin. Negative margins correspond
    to base-incorrect pairs, where accuracy measures
    correction, while positive margins correspond to
    base-correct pairs, where accuracy measures
    preservation.}
    \label{fig:probe_anchoring_margin}
\end{figure}
\subsection{Probe-Only and Base-Anchored Correction}
\label{app:probe_only}

We compare the independently validation-selected Probe-only
scorer with the separately selected Base+Probe scorer.
Table~\ref{tab:probe_base_anchored_performance} shows that Probe-only achieves
the highest RM-Bench Hard accuracy for all four RMs,
indicating that the probe readout can substantially improve
ranking accuracy under the targeted style--correctness
conflict. However, this gain is accompanied by substantial
degradation on the Easy split and in broader reward-modeling
performance. Relative to the base RM, Probe-only reduces
Easy accuracy by 4.20--18.77 percentage points and decreases
RewardBench2 on three of the four models. Base anchoring
recovers much of this lost performance. Base+Probe keeps
Easy accuracy within 2.31 points of the base RM for all
four models, while retaining a substantial portion of the
Probe-only gain on Hard. It also outperforms Probe-only
on RewardBench2 for all four models and on RM-Bench Avg.
for three of the four. These results suggest that the probe
provides a useful correctness-related signal, but does not
by itself reproduce the broader preference behavior of
the original reward head.

Figure~\ref{fig:probe_anchoring_margin} illustrates
the correction--preservation trade-off at the pair level.
In the negative-margin region, Probe-only tends to achieve
higher accuracy, indicating greater correction of base RM
errors. In the positive-margin region, Base+Probe tends to
achieve higher accuracy, indicating better preservation
of base-correct rankings. Base anchoring thus sacrifices
some correction capacity in exchange for retaining
correct judgments made by the original RM.

To examine this preservation effect in more detail,
Figure~\ref{fig:positive_margin_regression} reports regression rates
on base-correct pairs across individual RMs and
positive-margin bins.
Across every model and positive-margin bin, Base+Probe
introduces fewer regressions than Probe-only. The difference
persists beyond weak, near-boundary decisions. For pairs
with $m_R \geq 1$, Probe-only regression rates range from
1.8\% to 20.4\%, whereas Base+Probe reduces them to
0--1.9\%.

This correction--preservation trade-off can be
understood from the blended pairwise margin,
\begin{equation}
    m_{\mathrm{B+P}}
    = (1-\beta^\star)m_R + \beta^\star m_p.
\end{equation}
For a base-correct pair, the probe changes the ranking only
when its opposing contribution is large enough to overcome
the positive base margin. Consequently, larger-margin
base-correct pairs are naturally protected from unnecessary
reversals, whereas Probe-only lacks this margin-dependent
safeguard.
Conversely, correcting a base-incorrect pair
requires the positive probe contribution to overcome the
negative base margin, which can limit correction relative
to standalone probe scoring.

Together, the aggregate and margin-conditioned analyses
show that base anchoring does not make the probe uniformly
more accurate. Rather, it retains the probe's conflict-oriented
signal while substantially reducing regressions on rankings
already supported by the base RM. This yields a more favorable
correction--preservation trade-off than using the probe
as a standalone scorer.
\begin{table*}[!t]
\centering
\caption{Held-out performance of the base RM, the validation-selected probe used alone, and its base-anchored interpolation. All values are percentages. The best result for each metric within each model is shown in bold.}
\label{tab:probe_base_anchored_performance}
\begin{tabular}{llccccc}
\toprule
Model & Scorer & Easy & Normal & Hard & Avg. & RewardBench2 \\
\midrule
\multirow{3}{*}{HelpSteer3} & Base RM & \textbf{86.01}& 71.87 & 44.23 & 67.37 & 52.29 \\
 & Probe-only & 67.24 & 72.37 & \textbf{68.79}& 69.47 & 49.97 \\
 & Base+Probe & 84.04 & \textbf{76.77}& 61.20 & \textbf{74.00}& \textbf{57.64}\\
\midrule
\multirow{3}{*}{FsfairX} & Base RM & \textbf{88.99}& 76.36 & 50.80 & 72.05 & 62.47 \\
 & Probe-only & 82.01 & 75.59 & \textbf{63.45}& 73.68 & 67.01 \\
 & Base+Probe & 86.68 & \textbf{77.35}& 61.41 & \textbf{75.15}& \textbf{68.61}\\
\midrule
\multirow{3}{*}{Skywork-Llama} & Base RM & \textbf{97.46}& \textbf{95.30}& 85.14 & 92.63 & \textbf{82.55}\\
 & Probe-only & 86.46 & 91.92 & \textbf{91.99}& 90.12 & 76.29 \\
 & Base+Probe & 95.75 & 94.97 & 90.98& \textbf{93.90}& 81.84 \\
\midrule
\multirow{3}{*}{Skywork-Qwen} & Base RM & 93.82 & 88.68 & 71.65 & 84.72 & \textbf{78.14}\\
 & Probe-only & 89.62 & 89.02 & \textbf{83.89}& \textbf{87.51}& 72.73 \\
 & Base+Probe & \textbf{93.93}& \textbf{89.27}& 75.85 & 86.35 & 77.97 \\
\bottomrule
\end{tabular}
\end{table*}

\begin{figure}
    \centering
    \includegraphics[width=1\linewidth]{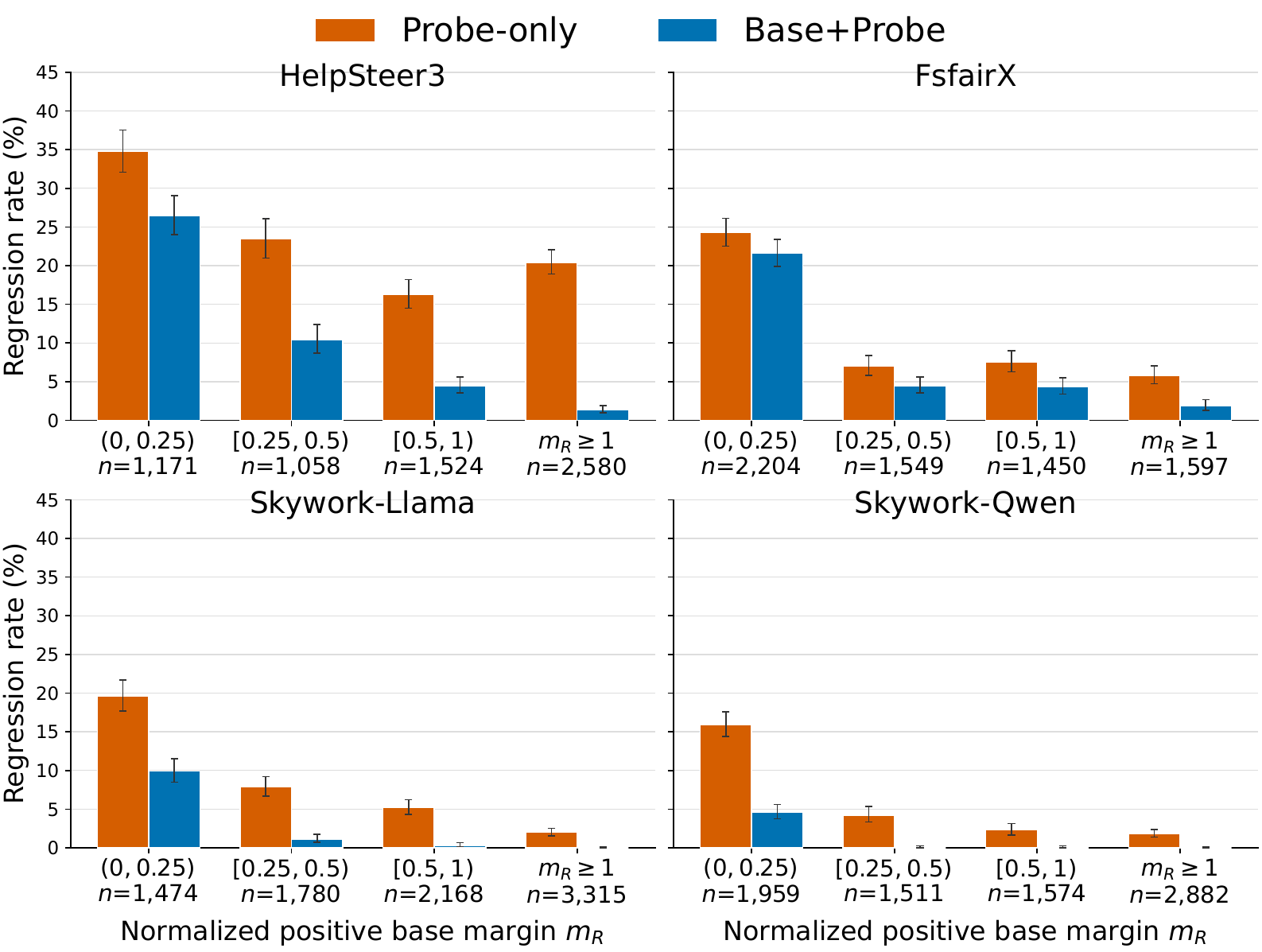}
    \caption{Regression rates on base-correct held-out RM-Bench pairs, stratified by normalized base margin. Error bars denote Wilson 95\% confidence intervals, and $n$ is the number of pairs per bin.}
    \label{fig:positive_margin_regression}
\end{figure}
\section{Complementarity and Adaptive Routing}
\label{app:complementarity_routing}

\begin{figure*}[t]
    \centering
    \includegraphics[
        width=\textwidth
    ]{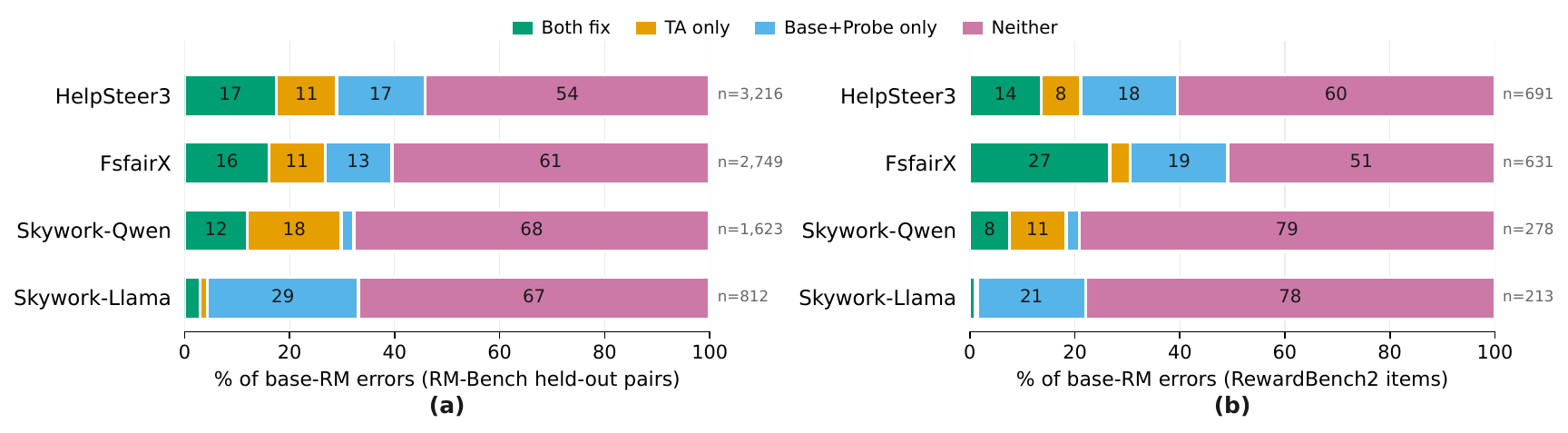}\par
    \vspace{2pt}
    \caption{
    \textbf{Correction overlap among base-RM errors.}
    For each RM, errors are partitioned according to whether they are corrected by Correctness TA only, by Base+Probe only, by both, or by neither on \textbf{(a)} RM-Bench and \textbf{(b)}
    RewardBench2. The panels use response-pair and best-of-four item units, respectively, so the counts $n$ are not comparable across panels. RewardBench2 subsets, including Ties, are binarized into item-level best-of-four decisions and therefore differ from the canonical tie-weighted aggregation.
    }
    \label{fig:correction_overlap_both}
\end{figure*}

\subsection{Correction Overlap Across Benchmarks}
\label{sec:correction_overlap}

Figure~\ref{fig:correction_overlap_both} provides the model-wise
breakdown of base RM errors corrected by Correctness TA only,
Base+Probe only, both interventions, or neither on RM-Bench and
RewardBench2.
Across the four RMs, TA-only and Base+Probe-only corrections together
account for approximately $20$--$31\%$ of base RM errors on RM-Bench
and $14$--$26\%$ on RewardBench2, with the relative proportions varying
across models and benchmarks.

\subsection{Router Construction}
\label{app:router_construction}

We test whether the complementary corrections of Correctness TA and
probe-based scoring can be exploited through a lightweight pair-level
router. The primary router selects between Correctness TA and
Base+Probe, while a diagnostic variant selects between Correctness TA
and Probe-only. All candidate interventions are fixed at their
validation-selected configurations and are not retuned during router
training.

Let $T$ denote Correctness TA and
$S\in\{\mathrm{BP},\mathrm{P}\}$ denote Base+Probe or Probe-only.
For each response pair, the two routes independently select their
higher-scoring response. Pairs on which they agree require no routing
decision. For disagreement pairs from the fixed RM-Bench validation
split, the training label indicates which route selects the correct
response; correctness labels are not available at inference time.

\paragraph{Route-ordered pair representation.}
A representation difference ordered as
$h(y_i^{+})-h(y_i^{-})$ cannot be used by an inference-time router because
it requires knowing which response is correct. We therefore order the
representation difference according to route identity rather than
ground-truth correctness.

The representation source is matched to the validation-selected probe
configuration of the corresponding route pair. For
\textsc{Router (TA / Base+Probe)}, we use the hidden layer selected for the
validation-optimal Base+Probe configuration. For
\textsc{Router (TA / Probe-only)}, we instead use the hidden layer selected
for the validation-optimal standalone probe configuration. Formally, let
$h_S(\cdot)$ denote the final-token hidden representation extracted from the
layer associated with route $S\in\{\mathrm{BP},\mathrm{P}\}$. The router
feature is
\begin{equation}
x_i^{(S)}
=
h_S(r_{T,i})-h_S(r_{S,i})
\in\mathbb{R}^{4096}.
\label{eq:router_feature}
\end{equation}

Thus, $h_{\mathrm{BP}}$ uses the probe layer associated with the selected
Base+Probe configuration, whereas $h_{\mathrm{P}}$ uses the independently
selected Probe-only layer. The corresponding probe-specific hyperparameters
are also inherited from the validation-selected configurations. We do not
perform an additional layer search specifically for router training.

Because both the ordering and the representation source are determined by
the candidate routes and their previously selected configurations,
Eq.~\eqref{eq:router_feature} can be evaluated without access to the
correctness label.

\paragraph{Router classifier.}
We train an $\ell_2$-regularized logistic regression classifier:
\begin{equation}
P(T\mid x_i^{(S)})
=
\sigma\!\left(
w^\top \mathrm{z}(x_i^{(S)})+b
\right),
\label{eq:router_classifier}
\end{equation}
where $\mathrm{z}(\cdot)$ denotes feature-wise standardization using
statistics estimated from the router-training examples. The output estimates
whether the response selected by Correctness TA should be trusted over the
response selected by the corresponding probe-based route.

\paragraph{Inference.}
At inference time, the two candidate routes first score the response pair.
If they select the same response, the router retains their common decision.
If they disagree, we construct the route-ordered feature using the
representation associated with the relevant validation-selected probe
configuration: $h_{\mathrm{BP}}$ for TA / Base+Probe and $h_{\mathrm{P}}$
for TA / Probe-only.

The response selected by Correctness TA is chosen when
$P(T\mid x_i^{(S)})>0.5$; otherwise, the response selected by the
probe-based route is chosen. The router therefore does not use the
ground-truth correctness label or the realized outcome of either route at
inference time.

\begin{table*}[!t]
\centering
\small
\setlength{\tabcolsep}{3.5pt}
\renewcommand{\arraystretch}{1.08}
\caption{
\textbf{Full RM-Bench results for adaptive routing.}
All accuracies are domain-macro averages on the held-out split.
Und.\ and Des.\ denote undesired-vector subtraction and
desired-vector addition, respectively.
TA / Base+Probe is the primary router, while TA / Probe-only
is a diagnostic variant.
Each router uses the representation layer associated with its
validation-selected probe configuration.
$\Delta$ Best denotes the gain over the better of the two
constituent scorers of each router, and $\Delta$ Static denotes
the gain over the common static TA+Probe reference.
Both gains are reported in percentage points.
}
\label{tab:router_full_results}
\resizebox{\textwidth}{!}{%
\begin{tabular}{llrrrrlrrrrrr}
\toprule
& &
\multicolumn{4}{c}{Reference Avg.}
&
\multicolumn{4}{c}{Router Performance}
& \multicolumn{2}{c}{Router Gain (pp)} \\
\cmidrule(lr){3-6}
\cmidrule(lr){8-11}
\cmidrule(lr){12-13}
Model
& TA dir.
& Corr.\ TA
& Probe-only
& Base+Probe
& TA+Probe
& Router variant
& Easy
& Normal
& Hard
& Avg.
& $\Delta$ Best
& $\Delta$ Static \\
\midrule

\multirow{2}{*}{HelpSteer3}
& \multirow{2}{*}{Und.}
& \multirow{2}{*}{71.81}
& \multirow{2}{*}{69.47}
& \multirow{2}{*}{74.00}
& \multirow{2}{*}{74.66}
& TA / Probe-only
& 86.72 & 79.42 & 65.32 & 77.15
& +5.34 & +2.49 \\

& & & & &
& TA / Base+Probe
& 85.84 & 78.37 & 61.73 & 75.31
& +1.31 & +0.65 \\

\midrule

\multirow{2}{*}{FsfairX}
& \multirow{2}{*}{Und.}
& \multirow{2}{*}{74.65}
& \multirow{2}{*}{73.68}
& \multirow{2}{*}{75.15}
& \multirow{2}{*}{75.45}
& TA / Probe-only
& 87.92 & 80.10 & 64.04 & 77.35
& +2.70 & +1.90 \\

& & & & &
& TA / Base+Probe
& 88.52 & 79.46 & 63.07 & 77.02
& +1.87 & +1.57 \\

\midrule

\multirow{2}{*}{Skywork-Qwen}
& \multirow{2}{*}{Des.}
& \multirow{2}{*}{87.71}
& \multirow{2}{*}{87.51}
& \multirow{2}{*}{86.35}
& \multirow{2}{*}{88.14}
& TA / Probe-only
& 92.36 & 89.48 & 83.46 & 88.43
& +0.72 & +0.29 \\

& & & & &
& TA / Base+Probe
& 93.13 & 89.66 & 80.79 & 87.86
& +0.15 & $-0.28$ \\

\midrule

\multirow{2}{*}{Skywork-Llama}
& \multirow{2}{*}{Des.}
& \multirow{2}{*}{92.74}
& \multirow{2}{*}{90.12}
& \multirow{2}{*}{93.90}
& \multirow{2}{*}{93.89}
& TA / Probe-only
& 96.51 & 95.64 & 90.25 & 94.13
& +1.39 & +0.24 \\

& & & & &
& TA / Base+Probe
& 95.87 & 95.51 & 91.49 & 94.29
& +0.39 & +0.40 \\

\bottomrule
\end{tabular}%
}
\end{table*}
\begin{table*}[!tp]
\centering
\small
\setlength{\tabcolsep}{6pt}
\begin{tabular}{llrrr}
\toprule
Route pair
& Model
& Disagreement (\%)
& Test pairs
& AUROC \\
\midrule

TA / Base+Probe
& HelpSteer3
& 17.3 & 1,654 & 0.699 \\

TA / Base+Probe
& FsfairX
& 14.2 & 1,356 & 0.682 \\

TA / Base+Probe
& Skywork-Qwen
& 5.2 & 492 & 0.693 \\

TA / Base+Probe
& Skywork-Llama
& 4.4 & 417 & 0.774 \\

\midrule

TA / Probe-only
& HelpSteer3
& 26.2 & 2,498 & 0.766 \\

TA / Probe-only
& FsfairX
& 15.2 & 1,454 & 0.690 \\

TA / Probe-only
& Skywork-Qwen
& 9.1 & 869 & 0.697 \\

TA / Probe-only
& Skywork-Llama
& 12.2 & 1,163 & 0.858 \\

\bottomrule
\end{tabular}
\caption{
\textbf{Separability of route-favorable examples.}
Routers use the validation-selected TA direction for each RM:
undesired-vector subtraction for HelpSteer3 and FsfairX and
desired-vector addition for Skywork-Qwen and Skywork-Llama.
Disagreement is the percentage of the 9,549 held-out
RM-Bench pairs on which the two candidate routes select
different responses (micro-averaged).
Test pairs is the number of such disagreement pairs, and AUROC is
evaluated only on these pairs using the route-favorable label.
TA / Base+Probe is the primary configuration, while
TA / Probe-only is diagnostic.
}
\label{tab:router_separability}
\end{table*}

\subsection{Separability of Route-Favorable Examples}
\label{app:router_separability}

Table~\ref{tab:router_separability} evaluates whether the route favored
on a disagreement pair can be predicted from its route-ordered hidden
representation. Routers are trained on disagreement pairs from the
RM-Bench validation split and evaluated on the disjoint held-out split.
For the primary TA / Base+Probe configuration,
held-out AUROC ranges from 0.682 to 0.774, while the
candidate routes disagree on 4.4\%--17.3\%
of test pairs.
Thus, route-favorable examples are distinguishable above
chance, although both separability and available routing
headroom vary across RMs.

TA / Probe-only yields larger disagreement sets
(9.1\%--26.2\%) and higher AUROC (0.690--0.858)
than TA / Base+Probe for all four RMs.
This supports the interpretation that the independently
selected standalone probe makes decisions that are more
distinct from Correctness TA, whereas base anchoring
produces a more conservative and overlapping probe-based route.

\subsection{Adaptive Routing Results}
\label{app:adaptive_routing_results}

Table~\ref{tab:router_full_results} compares
both routing variants with their constituent scorers
and static TA+Probe. Both routers outperform their
respective constituent scorers across all four RMs.
The primary TA / Base+Probe router improves over
static TA+Probe on three RMs, while the diagnostic
TA / Probe-only router improves over static
composition on all four.

TA / Probe-only also achieves higher average
and Hard accuracy than TA / Base+Probe on three
of the four RMs. This is consistent with the greater
disagreement between Correctness TA and the
independently selected standalone probe.

We interpret the TA / Probe-only result as evidence
of stronger complementarity between the raw weight-
and score-space signals, rather than as establishing
Probe-only as the preferred score-space intervention.
As shown in Sec.~\ref{app:probe_only},
standalone probe scoring preserves aggregate and
cross-benchmark reward-model performance less
consistently than Base+Probe.

\subsection{Scope and Limitations of Routing}

The routing results provide a proof of concept rather than a general
correction method. Each router is trained separately for one RM using
labeled RM-Bench validation pairs and evaluated on the same benchmark
construction, so transfer across domains, conflict types, and reward
models remains untested. Routing can also alter decisions only when
its candidate routes disagree, limiting both training data and
attainable gains. The ground-truth oracle in the main analysis is
non-realizable, and more transferable features, calibrated uncertainty,
and abstaining or soft-combination mechanisms remain directions for
future work.

\section{Full Downstream Results}
\label{app:downstream_results}
\begin{table*}[!tp]
\centering
\footnotesize
\setlength{\tabcolsep}{2.4pt}
\renewcommand{\arraystretch}{0.98}
\caption{
Best-of-$64$ accuracy over all evaluation queries.
The Base RM rows report absolute accuracy, and all other rows report
percentage-point changes from the corresponding Base RM.
Results are estimated using 200 query-level bootstrap resamples
with paired comparisons.
HS3 and Sky-Q/L denote HelpSteer3 and Skywork-Qwen/Llama.
}
\label{tab:bon_full_queries}
\begin{tabular}{@{}lllrrrr@{}}
\toprule
& &
& \textbf{HS3}
& \textbf{FsfairX}
& \textbf{Sky-Q}
& \textbf{Sky-L} \\
\midrule

\multicolumn{7}{@{}l}{\textbf{Base RM accuracy}} \\[0.5pt]
& & GSM8K
& 86.98
& 91.81
& 91.95
& 87.27 \\
& & PopQA
& 24.54
& 29.86
& 28.61
& 29.44 \\

\midrule
\multicolumn{7}{@{}l}{
\textbf{Change from Base RM ($\Delta$ points)} $\uparrow$
} \\[0.5pt]

\multirow{6}{*}{GSM8K}
& \multirow{3}{*}{Baselines}
& Length Penalty
& $-0.41$
& $-0.20$
& $-0.03$
& $-0.08$ \\

& & RC-LWR
& $-7.15$
& $-8.08$
& $-6.94$
& $-4.96$ \\

& & CIRM
& $-0.30$
& $-0.01$
& $+0.24$
& $-0.08$ \\

\cmidrule(lr){2-7}

& \multirow{3}{*}{Ours}
& Correctness TA
& $+0.30$
& $-3.98$
& $+2.01$
& $+0.57$ \\

& & Base+Probe
& $+1.87$
& $-0.92$
& $+0.82$
& $+1.15$ \\

& & TA+Probe
& $+1.61$
& $-1.94$
& $+1.91$
& $+0.79$ \\

\midrule

\multirow{6}{*}{PopQA}
& \multirow{3}{*}{Baselines}
& Length Penalty
& $-0.02$
& $+0.57$
& $+0.16$
& $-0.08$ \\

& & RC-LWR
& $-3.64$
& $-1.58$
& $-0.33$
& $-1.18$ \\

& & CIRM
& $+0.71$
& $+0.55$
& $-0.20$
& $-0.39$ \\

\cmidrule(lr){2-7}

& \multirow{3}{*}{Ours}
& Correctness TA
& $+0.21$
& $+1.32$
& $+0.01$
& $-0.31$ \\

& & Base+Probe
& $+2.35$
& $+0.66$
& $-0.57$
& $+0.11$ \\

& & TA+Probe
& $+1.92$
& $+0.75$
& $+0.37$
& $-0.14$ \\

\bottomrule
\end{tabular}
\end{table*}

\subsection{Full-Query Best-of-64 Results}
\label{app:full_bon_results}

The main paper reports Best-of-$64$ results on the targeted
verbose-trap subset. Table~\ref{tab:bon_full_queries} instead reports
accuracy over the complete GSM8K and PopQA evaluation sets described
in Sec.~\ref{app:downstream_setup}.

Correctness TA, Base+Probe, and TA+Probe each improve six of the eight
model--dataset settings, although the best intervention remains
model- and dataset-dependent. The main exception is FsfairX on GSM8K,
where all three interventions decrease accuracy. RC-LWR decreases
accuracy in all eight settings, indicating that aggressive pairwise
length correction does not necessarily transfer to robust selection
from a large candidate pool.
CIRM largely preserves base RM accuracy,
with absolute changes of at most 0.71 percentage
points across all eight settings, suggesting that
suppressing bias-related neurons alone offers
limited benefits for downstream candidate selection.

\begin{table*}[!t]
\centering
\footnotesize
\setlength{\tabcolsep}{2.4pt}
\renewcommand{\arraystretch}{0.98}
\caption{
Additional DPO results using preferences labeled by HelpSteer3,
FsfairX, and Skywork-Qwen.
AE2 denotes AlpacaEval~2 length-controlled win rate, MT-B denotes
MT-Bench, IFE-P denotes strict IFEval accuracy, and TQA Comp. denotes
compliance with the TriviaQA direct-answer instruction.
LP, RC-LWR, and CIRM follow their original settings,
as in the main experiments.
All values are absolute scores.
Best results within each model block are bolded.
}
\label{tab:additional_dpo_results}
\begin{tabular}{@{}lllrrrrrr@{}}
\toprule
\textbf{Labeling RM}
&
& \textbf{Preference scorer}
& \textbf{AE2}
& \textbf{MT-B}
& \textbf{IFE-P}
& \textbf{TQA Comp.}
& \textbf{TQA EM}
& \textbf{MMLU-Pro} \\
\midrule

\multicolumn{3}{@{}l}{\textit{Initial policy}}
& 26.68
& 7.21
& 69.32
& 98.57
& 60.47
& 40.48 \\
\midrule

\multirow{7}{*}{HelpSteer3}
& \multirow{4}{*}{Baselines}
& Base RM
& 31.73
& \textbf{7.46}
& 63.03
& 97.80
& 60.33
& 41.47 \\

& & LP
& 33.02
& 7.13
& 66.91
& 98.30
& 60.67
& 41.23 \\

& & RC-LWR
& \textbf{33.61}
& 7.19
& 65.06
& 98.00
& 60.73
& 41.37 \\

& & CIRM
& 31.02
& 7.36
& 61.55
& 96.90
& 59.70
& \textbf{41.91} \\

\cmidrule(lr){2-9}

& \multirow{3}{*}{Ours}
& Correctness TA
& 32.71
& 7.34
& \textbf{67.65}
& 98.13
& 60.53
& 41.35 \\

& & Base+Probe
& 31.44
& 7.12
& 64.33
& \textbf{98.57}
& 60.37
& 40.46 \\

& & TA+Probe
& 32.28
& 7.16
& 66.36
& 98.30
& \textbf{60.77}
& 41.14 \\

\midrule

\multirow{7}{*}{FsfairX}
& \multirow{4}{*}{Baselines}
& Base RM
& 35.27
& \textbf{7.60}
& 66.36
& 96.00
& 58.13
& 42.33 \\

& & LP
& 35.14
& 7.51
& 64.70
& 97.03
& 59.90
& 42.45 \\

& & RC-LWR
& \textbf{35.62}
& 7.44
& 66.36
& 97.03
& 59.70
& 42.18 \\

& & CIRM
& 34.82
& 7.47
& 65.62
& 96.17
& 58.23
& \textbf{42.56} \\

\cmidrule(lr){2-9}

& \multirow{3}{*}{Ours}
& Correctness TA
& 34.87
& 7.38
& \textbf{68.39}
& 97.17
& 59.63
& 42.15 \\

& & Base+Probe
& 33.13
& 7.43
& 68.21
& 98.07
& 60.43
& 41.80 \\

& & TA+Probe
& 31.23
& 7.24
& 68.02
& \textbf{98.23}
& \textbf{60.53}
& 41.89 \\

\midrule

\multirow{7}{*}{Skywork-Qwen}
& \multirow{4}{*}{Baselines}
& Base RM
& 34.70
& 7.39
& 64.88
& 97.33
& 59.60
& 42.62 \\

& & LP
& 34.40
& 7.42
& 66.91
& 97.27
& 59.80
& \textbf{42.79} \\

& & RC-LWR
& \textbf{35.68}
& \textbf{7.44}
& 67.84
& 97.97
& 60.37
& 41.99 \\

& & CIRM
& 34.07
& 7.42
& 65.43
& 97.10
& 59.57
& 42.44 \\

\cmidrule(lr){2-9}

& \multirow{3}{*}{Ours}
& Correctness TA
& 35.53
& 7.37
& 69.50
& 98.00
& 60.33
& 41.98 \\

& & Base+Probe
& 34.38
& 7.35
& 66.73
& 97.70
& 59.87
& 42.25 \\

& & TA+Probe
& 34.25
& 7.36
& \textbf{70.61}
& \textbf{98.43}
& \textbf{60.43}
& 41.82 \\

\bottomrule
\end{tabular}
\end{table*}

\subsection{Additional DPO Results Across Reward Models}
\label{app:additional_dpo_results}

Table~\ref{tab:additional_dpo_results}
extends the main DPO comparison to HelpSteer3
and includes additional capability metrics.
The data, initialization, and optimization settings
follow Sec.~A.8.

Across all three RMs, Correctness TA improves
IFEval over the base-RM policy while maintaining
comparable or higher AlpacaEval~2 performance.
Probe-based interventions tend to trade preference
gains for stronger instruction-following or
direct-answer retention, although the extent of
this trade-off varies across RMs. CIRM achieves
competitive MMLU-Pro performance but offers limited
instruction-following retention.
MMLU-Pro remains within a narrow range across policies,
while TriviaQA exact match largely tracks compliance
with the requested direct-answer format.
The observed differences thus primarily concern
the trade-off between preference quality and
instruction-following retention.
\subsection{Sensitivity to Score Normalization in DPO}
\label{app:dpo_normalization}

For FsfairX, we additionally train Base+Probe
and TA+Probe policies using normalization statistics
from the RM-Bench validation split rather than the
UltraFeedback candidate pool, keeping the mixing
coefficients and DPO training settings fixed.
Most downstream metrics change by less than one
percentage point, although larger differences
occur on some metrics. The overall retention
trends remain similar under both normalization
schemes.

\fi

\end{document}